\documentclass[10pt,twocolumn,letterpaper]{article}
\usepackage[pagenumbers]{cvpr}

\newcommand{\TODO}[1]{\textbf{\color{red}[TODO: #1]}}
\renewcommand{\TODO}[1]{}

\usepackage{microtype}

\usepackage{amsmath,amssymb,booktabs,multirow,xspace}
\usepackage{colortbl}
\definecolor{oursrow}{HTML}{F1EDF7}   %
\usepackage{graphicx}
\usepackage{algorithm}
\usepackage[noend]{algpseudocode}
\newcommand{\method}{WACA\xspace}   %
\newcommand{\E}{\mathbb{E}}
\newcommand{\KL}{\mathrm{KL}}

\definecolor{cvprblue}{rgb}{0.21,0.49,0.74}
\usepackage[pagebackref,breaklinks,colorlinks,allcolors=cvprblue]{hyperref}

\title{To Imagine Is to Decide:\\Post-Training World--Action Models with Hierarchical Credit Assignment}

\author{
Shengyuan Wang$^{1}$\quad Honglin Zhang$^{1}$\quad Fengli Xu$^{1}$\quad Wei Wu$^{2}$\quad Chen Gao$^{1\dagger}$\quad Yong Li$^{1\dagger}$\\
$^{1}$Tsinghua University\quad $^{2}$Manifold AI\\
{\small $^{\dagger}$Corresponding authors: {\tt chgao96@gmail.com}, {\tt liyong07@tsinghua.edu.cn}}
}

\begin{document}
\maketitle
\begin{abstract}
World--action models (WAMs) place a generative model of the future inside the policy: before acting, they imagine what will happen and then act under that imagination. This turns the world model from a predictor into a decision maker, and post-training has not yet followed this shift. We argue that to imagine is to decide: the generated future is a policy choice, so imagination should be trained by the task success it leads to. A future should be judged not only by how faithfully it predicts what will be seen, but by the success it enables for the current Actor, and post-training that adapts only the Actor leaves half of the policy untouched. We formalize a WAM as a two-step policy that first chooses a future and then acts under it, and cast post-training as hierarchical credit assignment across the two steps. The resulting procedure, \method (World--Action Credit Assignment), values candidate futures by executing them from the same history, shifts the World toward futures that the current Actor turns into success while keeping it grounded in what that Actor actually causes, and then aligns the Actor to the futures the improved World produces. On RoboTwin~2.0, \method attains the highest mean success on four nominal tasks (70.0\%, against 61.3\% for the strongest of PPO, FPO and WAM-RL and 52.5\% for Actor-only training), keeps its advantage over Actor-only training when each task is evaluated on 50 scenes, and generalizes to different WAMs and different datasets. Our analysis shows why the World must be trained as a decision maker: futures sampled from the same history are almost indistinguishable in appearance, yet where the outcome is still open their success rates differ by 21 percentage points (standard deviation), a difference that only execution reveals.
\end{abstract}

\section{Introduction}
\label{sec:intro}

\begin{figure*}[t]
  \centering
  \includegraphics[width=\textwidth]{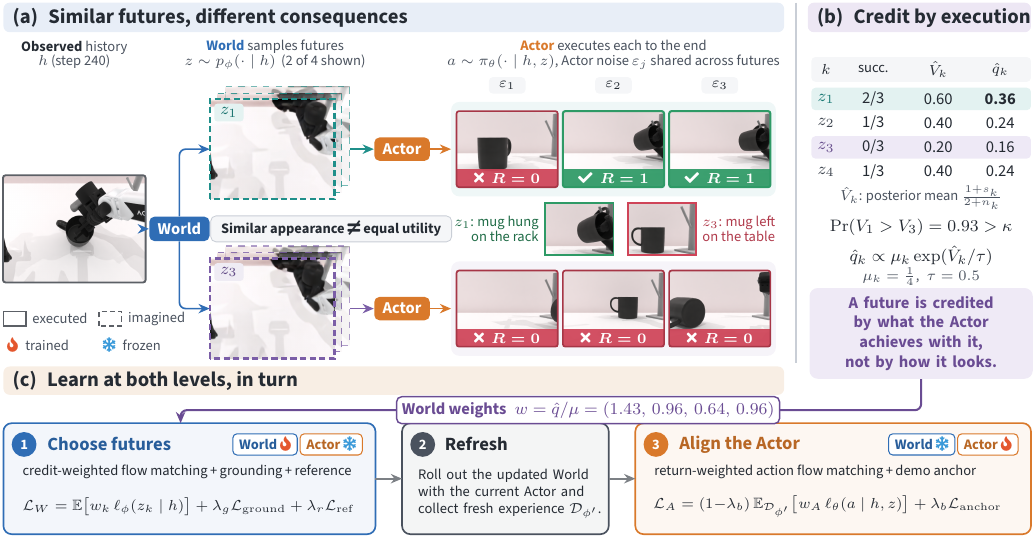}
  \caption{\textbf{The generated future is a policy choice.}
  (a)~From one observed history on hanging-mug, the World of a WAM samples four futures; the two shown look nearly identical. Executed to the end by the same Actor with the same three noise draws, one succeeds in two of the three and the other in none.
  (b)~\method credits each future by the return the current Actor achieves from it, checks that the ranking is reliable, and tilts the World's sampling distribution toward valuable futures.
  (c)~The World is updated toward credited futures while staying grounded in the Actor's own consequences; experience is then refreshed under the new World, and the Actor is realigned to the futures it now receives.
  All frames are real: dashed frames are decoded from the World's generated latents, solid frames are simulator observations.}
  \label{fig:teaser}
\end{figure*}

World--action models (WAMs) put a generative model of the future inside the policy~\cite{li2026lingbotva,bi2025motus,ye2026dreamzero,zhao2026faster}. Architectures differ in how video and actions are generated, interleaved or denoised jointly; in a main family of designs, the model first imagines how the scene will unfold, and the action generator is conditioned on that imagined future~\cite{li2026lingbotva,zhao2026faster}. The design inherits the visual priors of large-scale video generation and has produced strong manipulation policies~\cite{wu2024gr1,tian2025seer,hu2025vpp,li2025uva}. It also changes what a world model is. When the future is imagined \emph{in order to act}, the world model is no longer only a description of the world: it is part of the policy, and every future it generates is a decision about how the task will be attempted.

Post-training has not yet absorbed this change. Reinforcement learning on the action generator~\cite{schulman2017ppo,ren2024dppo,mcallister2025fpo,chen2025pirl} keeps the World fixed, as if the imagined future were given rather than chosen. Methods that also adapt the World train it to predict better: to reproduce successful videos~\cite{qian2026wamrl} or to match expert visual dynamics~\cite{ge2026vampo}. Both treat the World as a predictor whose quality is measured by appearance. Inside a WAM, however, the World's output is consumed by an Actor, and what matters is what that Actor can do with it. Two futures can be equally plausible while only one leads the current Actor to success, and a perfectly accurate future can depict a failure. \Cref{fig:teaser}(a) shows such a pair from our experiments.

We take the view that \textbf{the generated future is a policy choice}. A WAM is a two-step policy: it first chooses a future and then chooses actions under it, and both choices answer to the same criterion, task success. Under this view the return advantage of a decision decomposes into two parts (\cref{sec:two-step}): the value of a future, measured by what the \emph{current} Actor achieves under it, and the value of an action given that future. The decomposition tells each part what to learn from: the World's policy gradient depends only on the value of futures, and the Actor's only on the value of actions given the future. Actor-only training ignores the World's share of this signal, and training the World to predict better pursues a different target. Post-training becomes hierarchical credit assignment over the World--Action hierarchy. In reinforcement learning, credit assignment is the problem of attributing an outcome to the decisions that produced it~\cite{minsky1961steps,sutton2018rl}; in hierarchical policies, it means attributing the outcome separately to the high-level choices and to the low-level actions they condition~\cite{sutton1999options,nachum2018hiro}. Here the high-level choice is the generated future, and two consequences follow.

First, credit for a future must come from execution, not from appearance alone. Because a single return mixes the effects of the future and the actions, we estimate the value of a future by intervention: we restore a history, execute several candidate futures from it with shared Actor noise~\cite{ng2000pegasus,schulman2015trpo}, and compare their outcomes. The World is then shifted toward futures that the current Actor turns into success, while grounding keeps it an accurate model of what that Actor actually causes. The two forces apply together everywhere: where the outcome hinges on the chosen future, credit selects among futures; where it does not, grounding adapts the World to the current Actor's consequences. Second, the two steps are coupled. A new World changes the conditions under which the Actor acts, so experience gathered under the old World no longer describes the policy being improved. We therefore refresh interaction under the updated World and align the Actor to the futures it now produces. We call the resulting procedure \method, for World--Action Credit Assignment.

Our experiments support this view. On four nominal RoboTwin~2.0 tasks, \method reaches a mean success of 70.0\%, against 61.3\% for the strongest of PPO, FPO and WAM-RL and 52.5\% for Actor-only training, which can end below the pretrained policy while \method does not. The advantage over Actor-only training persists when each task is evaluated on 50 scenes, and does not come from additional interaction alone. On hanging-mug, scrambling or removing the credit, or aligning the Actor without refreshing its experience, returns success to the level of the pretrained policy, and the updated World improves even an Actor that was never trained with it. Finally, a direct measurement shows that the World's choice matters: where the outcome is still open, futures sampled from the same history differ in success rate by 21 percentage points (standard deviation), while their appearance barely tells them apart.

\noindent Our contributions are:
\begin{itemize}
  \item We identify the World of a WAM as a decision process in its own right: post-training a jointly modeled world and action cannot target the Actor alone, and a generated future should be credited by the success it enables, not only by its visual fidelity.
  \item We formalize WAM post-training as hierarchical credit assignment over the two-step policy, separating the value of a future from the value of actions given that future and showing that each part learns from its own level of credit. From this formulation we derive \method, which credits futures through execution, improves the World under grounding and reference constraints, and realigns the Actor to the futures the improved World generates.
  \item An empirical study on RoboTwin~2.0 manipulation tasks in which \method reaches the highest mean success on the nominal tasks (70.0\%, against 61.3\% for the strongest baseline and 52.5\% for Actor-only training). Mechanism experiments examine the roles of credit, refresh and alignment and measure how much the World's choice decides the outcome, and a generality study covers a second model family and a second benchmark.
\end{itemize}

\section{Related Work}
\label{sec:related}

\paragraph{World models inside and outside the policy.}
World models have long served decision making as learned simulators: an agent trains a model of the environment and learns behaviors from trajectories imagined in it~\cite{ha2018worldmodels,hafner2020dreamer,hafner2025dreamerv3} or plans with it~\cite{schrittwieser2020muzero}, and video generators serve as interactive simulators~\cite{yang2024unisim,bruce2024genie}. The model stays outside the policy and is trained to predict. Video-generation policies moved the world model into the policy, synthesizing a visual plan and recovering actions from it~\cite{du2023unipi,ko2024avdc,du2024vlp}. World--action models make this coupling native, generating futures and actions with autoregressive video--action sequences~\cite{li2026lingbotva,wu2024gr1}, joint video--action generation~\cite{guo2024pad,li2025uva,bi2025motus,ye2026dreamzero}, actions decoded from predicted futures~\cite{tian2025seer,hu2025vpp}, or designs that make future conditioning cheaper at inference~\cite{zhao2026faster}. Once the world model sits inside the policy, its samples are no longer forecasts consulted by a planner; they are the conditions under which actions are generated. Our work asks what post-training should optimize in this regime.

\paragraph{Post-training world--action models.}
Recent methods adapt the World with signals defined on the generated video. WAM-RL~\cite{qian2026wamrl} fits the World to successful rollouts and rewards the Actor for consistency between imagined and executed observations. VAMPO~\cite{ge2026vampo} optimizes video generation toward expert visual dynamics. EVA~\cite{wang2026eva} rewards videos whose decoded actions are smooth and within embodiment limits, and $R^2$-WAM~\cite{xu2026r2wam} repairs video--action consistency before rejecting actions whose imagined progress falls short of demonstrations. Other methods keep the future generator fixed and improve action generation on top of it, through an actor--critic adapter that refines the action chunks of a frozen WAM~\cite{ye2026halowa}, or through an action head trained with RL on value-map and task-success rewards while the video and value-map components stay frozen~\cite{fan2026aim}. These works establish that the two parts of a WAM can be trained together, and that fidelity, executability and consistency are useful properties of a future. They score a future by properties of the future itself, or keep the World fixed; none credits a future by the task success that the current Actor achieves when executing it. We instead treat the World as a decision maker and credit each future by that success, measured by execution rather than by appearance.

Further related work, on reinforcement learning for generative policies and on hierarchical credit assignment, is discussed in \cref{sec:supp-related}.

\section{Method}
\label{sec:method}

\begin{figure*}[t]
  \centering
  \includegraphics[width=\textwidth]{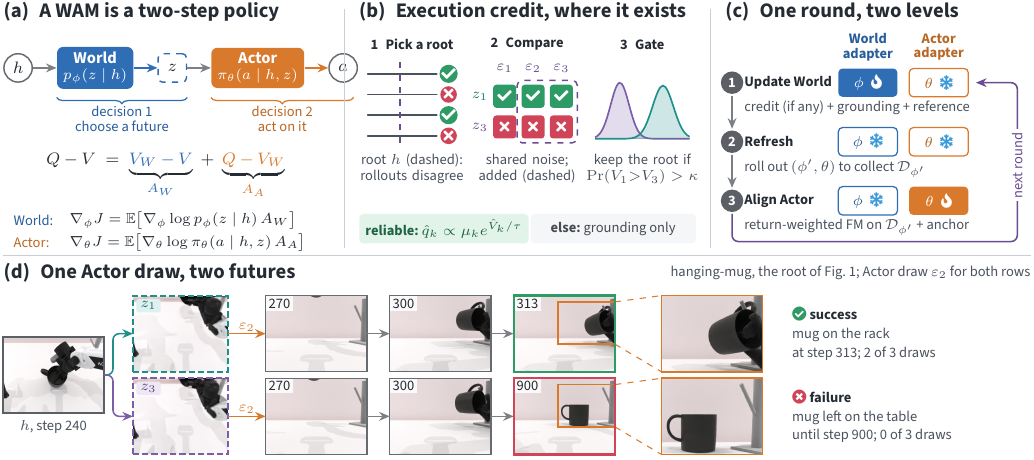}
  \caption{\textbf{Hierarchical credit assignment in a WAM.}
  (a)~The advantage splits into the value of the future to the current Actor, $A_W$, and of the action given that future, $A_A$; each part learns from its own term (\cref{sec:two-step}).
  (b)~$A_W$ is estimated by executing candidate futures with shared Actor noise at histories with mixed outcomes; reliably ranked histories tilt the World, elsewhere it is only grounded (\cref{sec:credit,sec:world}; schematic).
  (c)~One round: update the World (Actor frozen), refresh experience, realign the Actor (World frozen) (\cref{sec:actor,sec:procedure}).
  (d)~Executions from the root of \cref{fig:teaser} under one Actor draw: $z_1$ ends with the mug on the rack, $z_3$ with the mug on the table.}
  \label{fig:overview}
\end{figure*}

\Cref{fig:overview} summarizes the method. We first make precise that a WAM makes two decisions, one by the World and one by the Actor, and show what this implies for the learning signal each part should receive and where the World's decision matters most (\cref{sec:two-step}). The remaining subsections turn these implications into a procedure: estimating the value of futures by execution (\cref{sec:credit}), moving the World toward valuable futures without losing its grounding (\cref{sec:world}), and realigning the Actor to the futures the World now chooses (\cref{sec:actor}).

\subsection{A world--action model is a two-step policy}
\label{sec:two-step}

Let $h$ denote the observation history and instruction. In the main family of WAMs, the model first generates a future condition $z$, an internal video or latent prediction, and then generates an action chunk $a$ conditioned on it; for models that denoise both jointly, the same factorization describes their joint distribution:
\begin{equation}
  \rho_{\phi,\theta}(z,a\mid h)=p_\phi(z\mid h)\,\pi_\theta(a\mid h,z).
  \label{eq:factor}
\end{equation}
We call $p_\phi$ the \emph{World} and $\pi_\theta$ the \emph{Actor}. Post-training maximizes the expected return of closed-loop execution, $J(\phi,\theta)=\E_{\xi\sim\rho_{\phi,\theta}}[R(\xi)]$. In this objective $z$ is not an observation to be predicted but a sampled variable on which every subsequent action depends. It is a decision, and the World is the policy that makes it.

For the current policy define $Q(h,z,a)=\E[R\mid h,z,a]$, $V_W(h,z)=\E_{a\sim\pi_\theta}[Q(h,z,a)]$ and $V(h)=\E_{z\sim p_\phi}[V_W(h,z)]$. For a single decision (with several decisions per episode the same holds at each one, with reward-to-go returns), the advantage decomposes into two levels,
\begin{equation}
  \underbrace{Q-V}_{\text{total}}
  =\underbrace{V_W(h,z)-V(h)}_{A_W:\ \text{value of the future}}
  +\underbrace{Q(h,z,a)-V_W(h,z)}_{A_A:\ \text{value of the action given the future}} .
  \label{eq:split}
\end{equation}
$A_W$ asks which future helps the \emph{current} Actor; $A_A$ asks how to act well \emph{under} a given future. The identity itself is elementary. What matters is that it tells each part of the policy which signal to learn from.

\paragraph{Each level learns from its own credit.}
By the likelihood-ratio identity~\cite{williams1992reinforce,sutton2000pg}, with baselines $V(h)$ for the World and $V_W(h,z)$ for the Actor,
\begin{align}
  \nabla_\phi J&=\E\big[\nabla_\phi\log p_\phi(z\mid h)\,A_W(h,z)\big],\label{eq:pg}\\
  \nabla_\theta J&=\E\big[\nabla_\theta\log \pi_\theta(a\mid h,z)\,A_A(h,z,a)\big],\nonumber
\end{align}
where expectations are over decisions visited by $\rho_{\phi,\theta}$. This is the likelihood-ratio gradient of a policy with a sampled intermediate decision, with a baseline at each level; the World term follows because $\E_a[Q\mid h,z]=V_W(h,z)$. We use it for what it says the World should learn from: the value of a future to the Actor that will execute it. Read this way, common practices differ in what they ask of the World. Actor-only post-training optimizes $J(\phi_0,\theta)$ and leaves the first term at zero. Weighting generated futures by the full return of their episodes is unbiased for the first term, but it carries the variance of every action taken afterwards; with binary success and a few rollouts per history, the luck of those actions dominates the signal a future receives. Fitting the World to the videos of successful episodes changes the target as well: it moves the World toward what happened rather than among the futures it chose between, which makes it a better predictor of success, not a better chooser. Rewarding fidelity or similarity to expert dynamics measures a property that need not vary with $V_W$, and so carries no information about $A_W$ where the two are unrelated. \method instead estimates the World's credit by intervention, holding the history and the Actor's noise fixed, which removes most of the action-level variance, and it updates the two parts in the order in which they interact.

The gradients in \cref{eq:pg} are not directly usable for video and action generators whose likelihoods are intractable. We therefore follow the reweight-then-project template~\cite{peters2007rwr,peters2010reps,abdolmaleki2018mpo,peng2019awr} at each level: estimate credit, form an improved distribution over samples, and fit the generator to it by weighted flow matching~\cite{lipman2023flow,liu2023rectified,albergo2023interpolants}.

\subsection{Execution credit for generated futures}
\label{sec:credit}

$A_W$ cannot be read off a single trajectory, because one return confounds the future with the actions taken under it. We estimate it by intervention. From a rollout on a training scene we restore a reachable history $h$ in the simulator~\cite{ecoffet2021goexplore} (a \emph{root}; this requires the full simulator state, available during training), sample $K$ candidate futures $z_1,\dots,z_K\sim p_\phi(\cdot\mid h)$ by fixing the World's noise, and execute each candidate to the end of the episode with the current Actor. Actor noise is fixed per draw and shared across candidates, so candidates are compared under common random numbers~\cite{glasserman1992crn,ng2000pegasus}, as in branched rollouts for policy improvement~\cite{schulman2015trpo}, and the Actor's own stochasticity contributes less to their difference. With $n_i$ Actor draws of candidate $i$ and binary success $R_{ij}$, its value is $\hat V_i=\frac1{n_i}\sum_{j}R_{ij}$.

Credit is only as useful as it is reliable. With binary returns and a few draws, two equally good candidates often look different, and a history at which the Actor almost always succeeds or almost always fails offers no contrast at all. Execution credit therefore lives at the margin between success and failure, and we look for it there: roots are placed at histories where the current policy has mixed outcomes, additional draws are spent only on histories whose candidates disagree, and a history contributes credit only if the posterior probability, under independent $\mathrm{Beta}(1,1)$ priors, that its best candidate outperforms its worst~\cite{thompson1933} exceeds $\kappa=0.9$. At credited histories, $\hat V_i$ in \cref{eq:tilt} is the posterior mean, which shrinks differences supported by few draws. Restricting roots to mixed histories concentrates World updates on decisions that matter, by design; elsewhere the update is grounding alone (\cref{sec:world}). A lighter two-candidate configuration, used for four tasks in \cref{sec:exp}, compares $K=2$ candidates with two draws each at a fixed branching point and credits any history whose candidates differ, using raw means instead of the posterior gate.

\subsection{Choosing futures while staying grounded}
\label{sec:world}

At a credited history, the improved distribution over candidates solves a KL-regularized problem with the closed form
\begin{equation}
  \hat q_i=\frac{\mu_i\exp(\hat V_i/\tau)}{\sum_j\mu_j\exp(\hat V_j/\tau)},\qquad
  \langle\hat q-\mu,\hat V\rangle\ \ge\ \tau\,\KL(\hat q\,\|\,\mu)\ \ge 0 ,
  \label{eq:tilt}
\end{equation}
where $\mu$ is the sampling distribution, $\mu_i=1/K$ for i.i.d.\ candidates, and the inequality holds because $q=\mu$ is feasible. We project $\hat q$ back onto the generator by weighted flow matching~\cite{lipman2023flow} on the recorded candidates, with the Actor frozen. Write $\ell_{\phi}(z\mid h)=\E_{s,n}\big\|v_\phi(z_s,s\mid h)-(z-n)\big\|^2$, with $z_s=s\,z+(1-s)\,n$, $s\sim\mathcal U[0,1]$ and $n\sim\mathcal N(0,I)$, for the World's flow-matching loss on a future $z$. The World minimizes
\begin{equation}
\begin{aligned}
  \mathcal L_W={}&\E_{h\in\mathcal H_c}\Big[\sum_{i=1}^{K}\hat q_i\,\ell_{\phi}(z_i\mid h)\Big]\\
  &+\lambda_g\,\E_{(h,z)\sim\mathcal D}\big[\ell_{\phi}(z\mid h)\big]
  +\lambda_r\,\E\big\|v_\phi-v_{\phi_0}\big\|^2 ,
\end{aligned}
  \label{eq:world}
\end{equation}
where $\mathcal H_c$ is the set of credited histories. The first term equals $\E_{i\sim\mu}[w_i\,\ell_\phi(z_i\mid h)]$ with $w_i=\hat q_i/\mu_i$, so it fits the generator to the tilted distribution over the recorded candidates; with uniform $\mu$, $w_i=K\hat q_i$ averages to one at each history. In the second term $\mathcal D$ holds the observed futures, encoded by the World's video encoder, of all training rollouts of the current policy, successful or not; we call this term the grounding loss $\mathcal L_{\rm ground}$. The third, the reference loss $\mathcal L_{\rm ref}$, keeps the World's vector field close to its pretrained value $v_{\phi_0}$ on the same inputs. Where no history is credited, the first term is absent.

The terms express two requirements on a future that is to be acted upon: it should be \emph{valuable} to the Actor, and it should be \emph{executable} by it. Credit pursues the first, choosing among futures by their consequences; grounding secures the second, keeping the World an accurate model of what the current Actor actually causes. Neither suffices alone. A World that only chases credit can drift toward futures that look promising but cannot be realized, and a World that is only grounded predicts well without choosing. The balance between the two follows the task. Where the outcome hinges on the chosen future, credit drives the update; where it does not, as at histories the policy reliably wins or loses, the credit term is absent and the update adapts the World to the consequences of the current Actor. Both regimes are instances of the same principle, and \method runs in either without modification.

\subsection{Refreshing experience and realigning the Actor}
\label{sec:actor}

A World update changes the policy's first decision, and with it the distribution of conditions the Actor receives. The Actor learned $\pi_\theta(a\mid h,z)$ under the old marginal $p_{\phi}(z\mid h)$; under the updated $p_{\phi'}$ it is queried partly off its training support. Hierarchical reinforcement learning knows this coupling in one direction, where changes in the lower level alter what the higher level's past choices mean~\cite{nachum2018hiro,levy2019hac}. Inside a WAM it also runs the other way, within a single decision: improving the higher level invalidates the experience on which the lower level was trained. Reusing that experience would require importance ratios between old and new futures, which a video generator does not provide. \method therefore \emph{refreshes} interaction, collecting new trajectories with $(\phi',\theta)$ while keeping the generated futures, executed actions and returns, and then updates the Actor with the World frozen:
\begin{equation}
  \mathcal L_A=(1-\lambda_b)\,\E_{(h,z,a)\sim\mathcal D_{\phi'}}\big[w_A\,\ell_{\theta}(a\mid h,z)\big]+\lambda_b\,\mathcal L_{\rm anchor}.
  \label{eq:actor}
\end{equation}
Here $\ell_\theta$ is the Actor's flow-matching loss on an action chunk, defined as for the World, $w_A$ is an exponentiated leave-one-out return advantage among rollouts from the same scene, and $\mathcal L_{\rm anchor}$ is the same loss on demonstrations. The return advantage serves as a practical surrogate for $A_A$. Actor-only training uses the same objective, so the two methods differ only in the World and in the experience the Actor sees.

This step is policy improvement for the second decision under the new first decision. Its signal is the return weighting, computed on experience gathered under the futures the Actor will now face: actions that succeed under the updated World are raised relative to those that fail. Without refresh the same weights would be computed under futures the World no longer produces. The demonstration anchor keeps the Actor close to competent behaviour while its conditions move. Fitting the Actor to its own executions with uniform weights would leave it unchanged in expectation, so the alignment measured in \cref{sec:exp-mech} must come from weighting on refreshed data together with the anchor, which the ablations there test directly.

\subsection{The procedure}
\label{sec:procedure}

One round of \method (\cref{fig:overview}(c); pseudocode in \cref{alg:supp-method}) starts from a common checkpoint, estimates execution credit at TRAIN histories, updates the World with the Actor frozen, refreshes trajectories under the new World, and updates the Actor with the World frozen. The matched Actor-only baseline runs the last two steps with the original World and the same Actor objective, demonstrations, scenes and update count. In our implementation World and Actor are separate low-rank adapter blocks of a shared transformer, so each update touches only its own block. Action tokens attend to video tokens, so a World update also changes the features the Actor reads: the Actor's conditional then depends on $\phi$ as well, beyond the factorization of \cref{eq:factor}. This is one more reason the Actor must be realigned after every World update. Implementation details and hyperparameters are in \cref{sec:supp-impl}.

\paragraph{What can go wrong.}
An idealized analysis of a single decision, given in \cref{sec:supp-bound}, makes the two ways a World update can fail explicit: unreliable credit and imperfect projection of the tilted distribution onto the generator. The first is why credit is sought at the margin of success and gated by its reliability (\cref{sec:credit}); the second is why World steps are small, grounded and followed by Actor alignment. Whether the policy as a whole improves depends on the Actor learning to execute the new futures, which is what the refresh-and-align step provides and what our experiments test.

\section{Experiments}
\providecommand{\tk}[2]{\begin{tabular}[b]{@{}c@{}}#1\\#2\end{tabular}}
\label{sec:exp}

Four research questions guide our experiments. Does crediting generated futures improve task success beyond Actor-only training and representative RL methods (\cref{sec:exp-main})? Which parts of the procedure produce the gain, and is the coupling between World and Actor essential (\cref{sec:exp-mech})? Are generated futures better judged as choices than as predictions (\cref{sec:exp-choice})? When does execution credit help, and does the method apply to other models and benchmarks (\cref{sec:exp-credit,sec:exp-transfer})?

\subsection{Setup}
\label{sec:exp-setup}

\paragraph{Model.} We post-train the official LingBot-VA RoboTwin checkpoint~\cite{li2026lingbotva} with separate rank-4 LoRA adapters~\cite{hu2022lora} for World and Actor. Inference follows the native setting (25 World and 50 Action denoising steps); since post-training changes only adapter weights, a model post-trained by \method runs at the cost of the original, without test-time search. For can-to-basket, hanging-mug, move-stapler and shifted turn-switch we report the two-candidate configuration (\cref{sec:credit}); nominal turn-switch and shifted press-stapler use the full estimator with adaptive draws and the reliability gate. Implementation details, including all hyperparameters, are given in \cref{sec:supp-impl}.

\paragraph{Tasks.} We use RoboTwin~2.0 Hard tasks~\cite{chen2025robotwin2,mu2025robotwin} in two groups. \emph{Nominal tasks} are those on which the official checkpoint leaves room for improvement (Base success between roughly 30\% and 70\%): can-to-basket, hanging-mug, move-stapler and turn-switch. On most other RoboTwin tasks the checkpoint is near ceiling on expert-solvable scenes. \emph{Deployment-shift tasks} reproduce the situation that motivates post-training, a policy deployed under conditions it was not tuned for: we move the table along the $y$-axis of the workspace by 8\,cm for press-stapler and by 15\,cm for turn-switch. Evaluation scenes remain expert-solvable under the shift.

\paragraph{Protocol.} All methods start from the same checkpoint, collect feedback on the same eight training (TRAIN) scenes, and are evaluated on the same 20 held-out scenes with unseen background textures. We report success rates, and analyse the comparison with Actor-only training over paired scenes.

\paragraph{Baselines.} \emph{Actor-only}: the original World with the same anchor, data scale and update count; its Actor objective is selected by the same rule as that of \method. \emph{Flow-SDE PPO}~\cite{schulman2017ppo,chen2025pirl} and \emph{FPO}~\cite{mcallister2025fpo}: direct Actor RL on the same backbone. \emph{WAM-RL}~\cite{qian2026wamrl}: success-video World fitting with reconstruction-reward Actor training.

\subsection{Main results}
\label{sec:exp-main}

\begin{table*}[t]
  \centering\small
  \setlength{\tabcolsep}{5.6pt}
  \caption{\textbf{Main results.} Success rate (\%) on RoboTwin~2.0, 20 held-out scenes per task. All methods start from the same checkpoint and use the same TRAIN scenes. Methods are grouped by which part of the WAM they post-train (PPO: Flow-SDE PPO). The table-shift tasks move the table at deployment. Best per column in bold, second underlined.
  Hanging-mug over four training runs on 50 scenes is reported in the text.}
  \label{tab:main}
  \begin{tabular}{ll ccccc ccc}
    \toprule
    & & \multicolumn{5}{c}{\textit{Nominal setting}} & \multicolumn{3}{c}{\textit{Table shift}} \\
    \cmidrule(lr){3-7}\cmidrule(l){8-10}
    \textit{Post-trains} & Method & \tk{can-to-}{basket} & \tk{hanging-}{mug} & \tk{move-}{stapler} & \tk{turn-}{switch} & \textit{Mean}
      & \tk{press-}{stapler} & \tk{turn-}{switch} & \textit{Mean} \\
    \midrule
    \textit{none} & Base & 50 & \underline{30} & \underline{65} & \underline{65} & 52.5 & 75 & 60 & 67.5 \\
    \midrule
    \multirow{3}{*}{\textit{Actor}} & Actor-only & 70 & 15 & 60 & \underline{65} & 52.5 & \underline{80} & 50 & 65.0 \\
     & PPO & \textbf{90} & 20 & 45 & 55 & 52.5 & \underline{80} & 50 & 65.0 \\
     & FPO & \underline{85} & 25 & 60 & 55 & 56.3 & 75 & \textbf{70} & 72.5 \\
    \midrule
    \multirow{2}{*}{\textit{World + Actor}} & WAM-RL & \textbf{90} & \underline{30} & 55 & \textbf{70} & \underline{61.3} & \underline{80} & 50 & 65.0 \\
     & \cellcolor{oursrow}\textbf{\method (ours)} & \cellcolor{oursrow}\textbf{90} & \cellcolor{oursrow}\textbf{50} & \cellcolor{oursrow}\textbf{70} & \cellcolor{oursrow}\textbf{70} & \cellcolor{oursrow}\textbf{70.0} & \cellcolor{oursrow}\textbf{90} & \cellcolor{oursrow}\underline{65} & \cellcolor{oursrow}\textbf{77.5} \\
    \bottomrule
  \end{tabular}
\end{table*}

\Cref{tab:main} shows that crediting generated futures pays off beyond training the Actor alone. On the four nominal tasks, \method reaches the highest mean success, 70.0\%, against 61.3\% for WAM-RL, 56.3\% for FPO and 52.5\% for PPO and Actor-only, and it wins 21 of the 28 scenes on which it and Actor-only disagree, a difference of 17.5 points (95\% CI 5.0--30.0). The advantage persists when each nominal task is evaluated on 50 scenes: \method then wins 37 and loses 19 paired scenes against Actor-only ($p\approx0.02$, sign test~\cite{dixon1946sign}; see \cref{sec:supp-stats}). On hanging-mug, evaluated on 50 further scenes, \method reaches 33.5\% averaged over four training runs, against 28\% for the pretrained policy, 25.5\% for Actor-only and 22--24\% for PPO, FPO and WAM-RL. Summed over the four runs, \method succeeds more often than Actor-only training on 17 scenes and less often on 5 ($p\approx0.02$, sign test), and it is ahead in three of the four runs; none of its runs falls below the pretrained policy, whereas two of the four Actor-only runs do. Training the Actor alone ends below the pretrained policy on hanging-mug and move-stapler, while \method does not; with the same Actor objective, the difference lies in the World. WAM-RL also updates the World, but toward successful videos rather than by the consequences of its futures; it matches \method on can-to-basket and does not exceed the checkpoint on hanging-mug. Under a shifted table \method again reaches the highest mean success, 77.5\% against 72.5\% for FPO, 67.5\% for the pretrained policy and 65.0\% for Actor-only, PPO and WAM-RL. On turn-switch with the table moved by 15\,cm, Actor-only training falls below the pretrained policy (50\% vs.\ 60\%), whereas \method improves on it (65\%).

\subsection{Why both levels are needed}
\label{sec:exp-mech}

\begin{table}[t]
  \centering\small
  \setlength{\tabcolsep}{4.5pt}
  \caption{\textbf{Dissecting \method} on hanging-mug: one part of the procedure changed per row, evaluated on the same 50 scenes. All rows derive from the same training run of \method.}
  \label{tab:ablation}
  \begin{tabular}{l c}
    \toprule
    Variant (hanging-mug, 50 scenes) & Success (\%) \\
    \midrule
    \rowcolor{oursrow}\textbf{\method (full)} & \textbf{38} \\
    \midrule
    \multicolumn{2}{l}{\textit{Which level is trained}} \\
    \quad Base (no post-training) & 28 \\
    \quad Actor only, original World & 24 \\
    \quad World only, original Actor & 26 \\
    \quad Original World + \method Actor & 26 \\
    \quad Updated World + Actor-only Actor & 34 \\
    \midrule
    \multicolumn{2}{l}{\textit{How the World is updated}} \\
    \quad Permuted credit & 26 \\
    \quad Grounding and reference only & 28 \\
    \quad Uniform candidate weights & 30 \\
    \quad Shorter update (10 vs.\ 50 steps) & 24 \\
    \midrule
    \multicolumn{2}{l}{\textit{How the Actor is aligned}} \\
    \quad No refresh (pre-update feedback) & 30 \\
    \quad No return weighting & 24 \\
    \bottomrule
  \end{tabular}
\end{table}

\Cref{tab:ablation} removes one part of the procedure at a time on hanging-mug, the task where the choice of future matters most, and evaluates every variant on 50 scenes. Neither level alone reproduces the gain: updating only the World gives 26\% and training only the Actor 24\%, against 38\% for both. How the World is updated matters: permuting the credit among candidates, dropping it in favour of grounding alone, weighting candidates uniformly or shortening the World update all return success to 24--30\%, the range of the pretrained policy. How the Actor is aligned matters as well: aligning it on experience gathered before the World update, or without return weighting, gives 30\% and 24\%. The coupling runs in one direction. The Actor trained by \method needs its World: returned to the original World it falls to 26\%. The updated World, in contrast, also lifts the Actor that never saw it, to 34\%, so the improvement it encodes is not specific to one Actor. Nor is the gain explained by the additional interaction that \method spends on credit and refresh. Raising Actor-only training to the interaction budget of \method leaves it at 60\% on turn-switch, against 70\% for \method, and reducing \method to the budget of Actor-only training on a second hanging-mug run still yields 34\% against 28\% over 50 scenes (\cref{sec:supp-budget}).

\subsection{Futures are choices, not predictions}
\label{sec:exp-choice}

\begin{figure}[t]
  \centering
  \includegraphics[width=\linewidth]{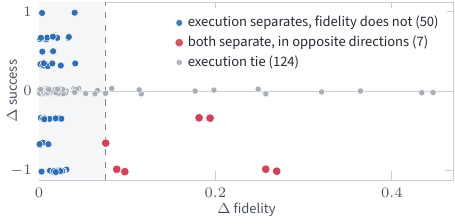}
  \caption{\textbf{Futures that look alike lead to different outcomes.} Each point is a pair of candidate futures sampled at the same TRAIN history (181 pairs, 41 histories, four tasks). $\Delta$\,fidelity: how much more faithful one future is to the executed outcome, oriented to be non-negative; $\Delta$\,success: how much more often the Actor succeeds with that future, so negative values mean execution disagrees with fidelity. Shaded: the fidelity variation between two executions of the same future. Execution ties are jittered vertically.}
  \label{fig:choice}
\end{figure}

The central claim of this paper is that a generated future should be judged by what it enables rather than by how it looks. \Cref{fig:choice} tests the claim on every pair of candidate futures in our credit data. By appearance the candidates are almost interchangeable: fidelity separates only 19 of 181 pairs beyond the variation between two executions of the same future. By outcome they are not: execution separates 57 pairs, three times as many. Where both separate a pair, they point in opposite directions (7 of 7), and similarity to other candidates' successful executions, the signal behind success-video fitting, agrees with execution at chance level (23 of 47). Appearance therefore cannot tell the World which of its futures to choose; only their consequences can. In \method the two signals have different jobs: credit decides which futures to prefer where the outcome depends on the choice, and grounding, itself a fidelity term, keeps the chosen futures executable.

\subsection{When does execution credit help?}
\label{sec:exp-credit}

\paragraph{Where to look for credit.}
Execution credit exists only where the choice of future can change the outcome, so it must be sought where the current policy is at the margin between success and failure. On hanging-mug, branching every scene at a fixed early point yields no reliably ranked history, whereas placing roots in scenes with mixed outcomes yields two of seven; across tasks, the availability of credit tracks how often the current policy has mixed outcomes (statistics in \cref{sec:supp-credit}). We measure how much the choice matters at such histories directly: at 511 restored histories over 19 tasks and two WAMs, we execute several futures sampled by the World, each under the same set of Actor draws. At 31\% of the histories the outcome is still open, with both successes and failures among the executions. There, the futures sampled by the World differ markedly in how often the Actor succeeds with them: after removing the variation expected from the Actor's own draws, their success probability varies with a standard deviation of 21 percentage points (95\% CI 14--27), comparable to choosing between a future that succeeds 30\% of the time and one that succeeds 70\% of the time (the estimator and this correspondence are derived in \cref{sec:supp-credit}).

\paragraph{Credit and grounding work together.}
Because execution credit lives at the margin of success, a single round credits only a few histories, and the World update combines it with grounding everywhere. The two terms serve one objective from different sides. Credit tells the World which futures to prefer where the choice decides the outcome; grounding keeps the World faithful to what the current Actor actually causes, so that the preferred futures remain executable; and the refreshed Actor update teaches the Actor to act on the futures the World now produces. The ablations of \cref{tab:ablation} show that the gain needs both: permuting the credit or keeping only grounding returns success to the level of the pretrained policy. How the gain divides among the parts depends on the task.

\subsection{Generality across models and benchmarks}
\label{sec:exp-transfer}

\begin{table}[t]
  \centering\small
  \setlength{\tabcolsep}{2.4pt}
  \caption{\textbf{Generality.} \method applied to another WAM (FasterWAM on RoboTwin) and to another benchmark (LingBot-VA on LIBERO). Success rate (\%), 20 scenes; AO: Actor-only. Shifted layout: objects displaced toward LIBERO-PRO~\cite{zhou2025liberopro} swap positions.}
  \label{tab:transfer}
  \begin{tabular}{ll ccc}
    \toprule
    Model & Task & Base & AO & \method \\
    \midrule
    FasterWAM  & object-to-basket & 65 & 60 & \textbf{75} \\
    LingBot-VA & LIBERO, shifted layout & 25 & 25 & \textbf{35} \\
    \bottomrule
  \end{tabular}
\end{table}

\Cref{tab:transfer} applies the same procedure to a WAM with a different architecture, FasterWAM~\cite{zhao2026faster}, and to a different benchmark, LIBERO~\cite{liu2023libero}, with LingBot-VA~\cite{li2026lingbotva}. In both settings \method improves over both Actor-only training and the checkpoint. On FasterWAM, Actor-only post-training falls below the checkpoint (60\% vs.\ 65\%), while \method raises success to 75\%; on the shifted LIBERO layout, where Actor-only training matches the checkpoint, \method improves both by 10 points.

\section{Conclusion}
\label{sec:conclusion}

World--action models have made imagination part of acting, and post-training must follow: the World is a decision maker, and the future it generates should be judged by what the Actor achieves with it, not only by how faithfully it predicts what will be seen. When a world model serves a planner from the outside, fidelity is the natural criterion; inside the policy it becomes necessary but no longer sufficient. Grounding asks the World to be faithful to the consequences of the current Actor; credit asks it to prefer the futures that pay off. Our measurements make the difference concrete: futures that a fidelity criterion can hardly tell apart differ in success rate by about 20 percentage points, so only their consequences can tell the World where its choice matters (\cref{fig:choice} and \cref{sec:exp-credit}). Credit assignment over the World--Action hierarchy yields a simple discipline: choose futures the Actor can turn into success, and teach the Actor to act on them.

\paragraph{Limitations and future work.}
Owing to our limited computational resources, we post-train World and Actor with low-rank adapters; full fine-tuning may raise what post-training can achieve. \method is also an online, on-policy procedure that collects fresh interaction in every round, and reusing past executions off-policy could further improve its sample efficiency. More broadly, the structure we exploit is not specific to robots. Any system that generates an intermediate, such as a visual plan or a chain of reasoning~\cite{wei2022cot}, and then acts conditioned on it faces the same question of whether to credit the intermediate by its fidelity or by its consequences; reinforcement learning with verifiable rewards already scores reasoning chains by the answers they lead to~\cite{guo2025deepseekr1}. As generative models of the world increasingly sit inside the policies they serve, we believe they should be trained as part of those policies. Further discussion is given in \cref{sec:supp-discussion}.

{
    \small
    \bibliographystyle{ieeenat_fullname}
    \bibliography{main}

\begin{thebibliography}{72}
\providecommand{\natexlab}[1]{#1}
\providecommand{\url}[1]{\texttt{#1}}
\expandafter\ifx\csname urlstyle\endcsname\relax
  \providecommand{\doi}[1]{doi: #1}\else
  \providecommand{\doi}{doi: \begingroup \urlstyle{rm}\Url}\fi

\bibitem[Abdolmaleki et~al.(2018)Abdolmaleki, Springenberg, Tassa, Munos,
  Heess, and Riedmiller]{abdolmaleki2018mpo}
Abbas Abdolmaleki, Jost~Tobias Springenberg, Yuval Tassa, Remi Munos, Nicolas
  Heess, and Martin Riedmiller.
\newblock Maximum a posteriori policy optimisation.
\newblock In \emph{International Conference on Learning Representations}, 2018.

\bibitem[Agarwal et~al.(2021)Agarwal, Schwarzer, Castro, Courville, and
  Bellemare]{agarwal2021precipice}
Rishabh Agarwal, Max Schwarzer, Pablo~Samuel Castro, Aaron Courville, and
  Marc~G. Bellemare.
\newblock Deep reinforcement learning at the edge of the statistical precipice.
\newblock In \emph{Advances in Neural Information Processing Systems}, 2021.

\bibitem[Albergo and Vanden-Eijnden(2023)]{albergo2023interpolants}
Michael~S. Albergo and Eric Vanden-Eijnden.
\newblock Building normalizing flows with stochastic interpolants.
\newblock In \emph{International Conference on Learning Representations}, 2023.

\bibitem[Bacon et~al.(2017)Bacon, Harb, and Precup]{bacon2017optioncritic}
Pierre-Luc Bacon, Jean Harb, and Doina Precup.
\newblock The option-critic architecture.
\newblock In \emph{AAAI Conference on Artificial Intelligence}, 2017.

\bibitem[Bi et~al.(2025)Bi, Tan, Xie, Wang, Huang, Liu, Zhao, Feng, Xiang,
  Rong, Zhao, Liu, Su, Ma, Su, and Zhu]{bi2025motus}
Hongzhe Bi, Hengkai Tan, Shenghao Xie, Zeyuan Wang, Shuhe Huang, Haitian Liu,
  Ruowen Zhao, Yao Feng, Chendong Xiang, Yinze Rong, Hongyan Zhao, Hanyu Liu,
  Zhizhong Su, Lei Ma, Hang Su, and Jun Zhu.
\newblock Motus: A unified latent action world model, 2025.
\newblock Version 2; official implementation https://github.com/thu-ml/Motus.

\bibitem[Black et~al.(2024)Black, Janner, Du, Kostrikov, and
  Levine]{black2024ddpo}
Kevin Black, Michael Janner, Yilun Du, Ilya Kostrikov, and Sergey Levine.
\newblock Training diffusion models with reinforcement learning.
\newblock In \emph{International Conference on Learning Representations}, 2024.

\bibitem[Bruce et~al.(2024)Bruce, Dennis, Edwards, Parker-Holder, Shi, Hughes,
  Lai, Mavalankar, Steigerwald, Apps, Aytar, Bechtle, Behbahani, Chan, Heess,
  Gonzalez, Osindero, Ozair, Reed, Zhang, Zolna, Clune, de~Freitas, Singh, and
  Rockt{\"a}schel]{bruce2024genie}
Jake Bruce, Michael Dennis, Ashley Edwards, Jack Parker-Holder, Yuge Shi,
  Edward Hughes, Matthew Lai, Aditi Mavalankar, Richie Steigerwald, Chris Apps,
  Yusuf Aytar, Sarah Bechtle, Feryal Behbahani, Stephanie Chan, Nicolas Heess,
  Lucy Gonzalez, Simon Osindero, Sherjil Ozair, Scott Reed, Jingwei Zhang,
  Konrad Zolna, Jeff Clune, Nando de Freitas, Satinder Singh, and Tim
  Rockt{\"a}schel.
\newblock Genie: Generative interactive environments.
\newblock In \emph{International Conference on Machine Learning}, pages
  4603--4623, 2024.

\bibitem[Buesing et~al.(2019)Buesing, Weber, Zwols, Heess, Racani{\`e}re, Guez,
  and Lespiau]{buesing2019woulda}
Lars Buesing, Theophane Weber, Yori Zwols, Nicolas Heess, S{\'e}bastien
  Racani{\`e}re, Arthur Guez, and Jean-Baptiste Lespiau.
\newblock Woulda, coulda, shoulda: Counterfactually-guided policy search.
\newblock In \emph{International Conference on Learning Representations}, 2019.

\bibitem[Chen et~al.(2025)Chen, Liu, Zhang, Guo, Xu, Lin, Zang, Li, Zhang, Yu,
  Fan, Huang, Wang, and Yu]{chen2025pirl}
Kang Chen, Zhihao Liu, Tonghe Zhang, Zhen Guo, Si Xu, Hao Lin, Hongzhi Zang,
  Xiang Li, Quanlu Zhang, Zhaofei Yu, Guoliang Fan, Tiejun Huang, Yu Wang, and
  Chao Yu.
\newblock {$\pi_{\mathrm{RL}}$}: Online {RL} fine-tuning for flow-based
  vision-language-action models, 2025.
\newblock Version 3, revised January 2026.

\bibitem[Chen et~al.(2026)Chen, Chen, Chen, Cai, Liu, Li, Liang, Lin, Ge, Gu,
  Deng, Guo, Nian, Xie, Chen, Su, Xu, Liu, Hu, Gao, Wang, Liang, Qin, Yang,
  Luo, and Mu]{chen2025robotwin2}
Tianxing Chen, Zanxin Chen, Baijun Chen, Zijian Cai, Yibin Liu, Zixuan Li,
  Qiwei Liang, Xianliang Lin, Yiheng Ge, Zhenyu Gu, Weiliang Deng, Yubin Guo,
  Tian Nian, Xuanbing Xie, Qiangyu Chen, Kailun Su, Tianling Xu, Guodong Liu,
  Mengkang Hu, Huan-ang Gao, Kaixuan Wang, Zhixuan Liang, Yusen Qin, Xiaokang
  Yang, Ping Luo, and Yao Mu.
\newblock {RoboTwin} 2.0: A scalable data generator and benchmark with strong
  domain randomization for robust bimanual robotic manipulation.
\newblock In \emph{International Conference on Machine Learning}, 2026.

\bibitem[Dayan and Hinton(1992)]{dayan1992feudal}
Peter Dayan and Geoffrey~E. Hinton.
\newblock Feudal reinforcement learning.
\newblock In \emph{Advances in Neural Information Processing Systems}, 1992.

\bibitem[Dixon and Mood(1946)]{dixon1946sign}
Wilfrid~J. Dixon and Alexander~M. Mood.
\newblock The statistical sign test.
\newblock \emph{Journal of the American Statistical Association}, 41\penalty0
  (236):\penalty0 557--566, 1946.

\bibitem[Du et~al.(2023)Du, Yang, Dai, Dai, Nachum, Tenenbaum, Schuurmans, and
  Abbeel]{du2023unipi}
Yilun Du, Mengjiao Yang, Bo Dai, Hanjun Dai, Ofir Nachum, Joshua~B. Tenenbaum,
  Dale Schuurmans, and Pieter Abbeel.
\newblock Learning universal policies via text-guided video generation.
\newblock In \emph{Advances in Neural Information Processing Systems}, 2023.

\bibitem[Du et~al.(2024)Du, Yang, Florence, Xia, Wahid, Ichter, Sermanet, Yu,
  Abbeel, Tenenbaum, Kaelbling, Zeng, and Tompson]{du2024vlp}
Yilun Du, Sherry Yang, Pete Florence, Fei Xia, Ayzaan Wahid, Brian Ichter,
  Pierre Sermanet, Tianhe Yu, Pieter Abbeel, Joshua~B. Tenenbaum, Leslie~Pack
  Kaelbling, Andy Zeng, and Jonathan Tompson.
\newblock Video language planning.
\newblock In \emph{International Conference on Learning Representations}, 2024.

\bibitem[Ecoffet et~al.(2021)Ecoffet, Huizinga, Lehman, Stanley, and
  Clune]{ecoffet2021goexplore}
Adrien Ecoffet, Joost Huizinga, Joel Lehman, Kenneth~O. Stanley, and Jeff
  Clune.
\newblock First return, then explore.
\newblock \emph{Nature}, 590\penalty0 (7847):\penalty0 580--586, 2021.

\bibitem[Efron(1979)]{efron1979bootstrap}
Bradley Efron.
\newblock Bootstrap methods: Another look at the jackknife.
\newblock \emph{The Annals of Statistics}, 7\penalty0 (1):\penalty0 1--26,
  1979.

\bibitem[Fan et~al.(2026)Fan, Xu, Cao, Zhang, Yuan, and Chen]{fan2026aim}
Liaoyuan Fan, Zetian Xu, Chen Cao, Wenyao Zhang, Mingqi Yuan, and Jiayu Chen.
\newblock {AIM}: Intent-aware unified world action modeling with spatial value
  maps, 2026.

\bibitem[Fan et~al.(2023)Fan, Watkins, Du, Liu, Ryu, Boutilier, Abbeel,
  Ghavamzadeh, Lee, and Lee]{fan2023dpok}
Ying Fan, Olivia Watkins, Yuqing Du, Hao Liu, Moonkyung Ryu, Craig Boutilier,
  Pieter Abbeel, Mohammad Ghavamzadeh, Kangwook Lee, and Kimin Lee.
\newblock {DPOK}: Reinforcement learning for fine-tuning text-to-image
  diffusion models.
\newblock In \emph{Advances in Neural Information Processing Systems}, 2023.

\bibitem[Foerster et~al.(2018)Foerster, Farquhar, Afouras, Nardelli, and
  Whiteson]{foerster2018coma}
Jakob Foerster, Gregory Farquhar, Triantafyllos Afouras, Nantas Nardelli, and
  Shimon Whiteson.
\newblock Counterfactual multi-agent policy gradients.
\newblock In \emph{AAAI Conference on Artificial Intelligence}, pages
  2974--2982, 2018.

\bibitem[Ge et~al.(2026)Ge, Ding, Yin, Wang, Xie, Wang, Wang, Li, Suo, Song,
  Zhao, Lyu, Fan, Li, Cheng, Chi, Ge, Luo, and Wang]{ge2026vampo}
Zirui Ge, Pengxiang Ding, Baohua Yin, Qishen Wang, Zhiyong Xie, Yemin Wang,
  Jinbo Wang, Hengtao Li, Runze Suo, Wenxuan Song, Han Zhao, Shangke Lyu,
  Zhaoxin Fan, Haoang Li, Ran Cheng, Cheng Chi, Huibin Ge, Yaozhi Luo, and
  Donglin Wang.
\newblock {VAMPO}: Policy optimization for improving visual dynamics in video
  action models, 2026.
\newblock Version 1.

\bibitem[Glasserman and Yao(1992)]{glasserman1992crn}
Paul Glasserman and David~D. Yao.
\newblock Some guidelines and guarantees for common random numbers.
\newblock \emph{Management Science}, 38\penalty0 (6):\penalty0 884--908, 1992.

\bibitem[Guo et~al.(2025)]{guo2025deepseekr1}
Daya Guo et~al.
\newblock {DeepSeek-R1} incentivizes reasoning in {LLMs} through reinforcement
  learning.
\newblock \emph{Nature}, 645\penalty0 (8081):\penalty0 633--638, 2025.

\bibitem[Guo et~al.(2024)Guo, Hu, Zhang, Wang, Chen, Lu, and Chen]{guo2024pad}
Yanjiang Guo, Yucheng Hu, Jianke Zhang, Yen-Jen Wang, Xiaoyu Chen, Chaochao Lu,
  and Jianyu Chen.
\newblock Prediction with action: Visual policy learning via joint denoising
  process.
\newblock In \emph{Advances in Neural Information Processing Systems}, 2024.

\bibitem[Ha and Schmidhuber(2018)]{ha2018worldmodels}
David Ha and J{\"u}rgen Schmidhuber.
\newblock Recurrent world models facilitate policy evolution.
\newblock In \emph{Advances in Neural Information Processing Systems}, 2018.

\bibitem[Haarnoja et~al.(2018)Haarnoja, Hartikainen, Abbeel, and
  Levine]{haarnoja2018latent}
Tuomas Haarnoja, Kristian Hartikainen, Pieter Abbeel, and Sergey Levine.
\newblock Latent space policies for hierarchical reinforcement learning.
\newblock In \emph{International Conference on Machine Learning}, 2018.

\bibitem[Hafner et~al.(2020)Hafner, Lillicrap, Ba, and
  Norouzi]{hafner2020dreamer}
Danijar Hafner, Timothy Lillicrap, Jimmy Ba, and Mohammad Norouzi.
\newblock Dream to control: Learning behaviors by latent imagination.
\newblock In \emph{International Conference on Learning Representations}, 2020.

\bibitem[Hafner et~al.(2025)Hafner, Pasukonis, Ba, and
  Lillicrap]{hafner2025dreamerv3}
Danijar Hafner, Jurgis Pasukonis, Jimmy Ba, and Timothy Lillicrap.
\newblock Mastering diverse control tasks through world models.
\newblock \emph{Nature}, 640\penalty0 (8059):\penalty0 647--653, 2025.

\bibitem[Harutyunyan et~al.(2019)Harutyunyan, Dabney, Mesnard, Azar, Piot,
  Heess, van Hasselt, Wayne, Singh, Precup, and Munos]{harutyunyan2019hca}
Anna Harutyunyan, Will Dabney, Thomas Mesnard, Mohammad Azar, Bilal Piot,
  Nicolas Heess, Hado van Hasselt, Greg Wayne, Satinder Singh, Doina Precup,
  and Remi Munos.
\newblock Hindsight credit assignment.
\newblock In \emph{Advances in Neural Information Processing Systems}, 2019.

\bibitem[Henderson et~al.(2018)Henderson, Islam, Bachman, Pineau, Precup, and
  Meger]{henderson2018matters}
Peter Henderson, Riashat Islam, Philip Bachman, Joelle Pineau, Doina Precup,
  and David Meger.
\newblock Deep reinforcement learning that matters.
\newblock In \emph{AAAI Conference on Artificial Intelligence}, 2018.

\bibitem[Hu et~al.(2022)Hu, Shen, Wallis, Allen-Zhu, Li, Wang, Wang, and
  Chen]{hu2022lora}
Edward~J. Hu, Yelong Shen, Phillip Wallis, Zeyuan Allen-Zhu, Yuanzhi Li, Shean
  Wang, Lu Wang, and Weizhu Chen.
\newblock {LoRA}: Low-rank adaptation of large language models.
\newblock In \emph{International Conference on Learning Representations}, 2022.

\bibitem[Hu et~al.(2025)Hu, Guo, Wang, Chen, Wang, Zhang, Sreenath, Lu, and
  Chen]{hu2025vpp}
Yucheng Hu, Yanjiang Guo, Pengchao Wang, Xiaoyu Chen, Yen-Jen Wang, Jianke
  Zhang, Koushil Sreenath, Chaochao Lu, and Jianyu Chen.
\newblock Video prediction policy: A generalist robot policy with predictive
  visual representations.
\newblock In \emph{International Conference on Machine Learning}, 2025.

\bibitem[Ko et~al.(2024)Ko, Mao, Du, Sun, and Tenenbaum]{ko2024avdc}
Po-Chen Ko, Jiayuan Mao, Yilun Du, Shao-Hua Sun, and Joshua~B. Tenenbaum.
\newblock Learning to act from actionless videos through dense correspondences.
\newblock In \emph{International Conference on Learning Representations}, 2024.

\bibitem[Levy et~al.(2019)Levy, Konidaris, Platt, and Saenko]{levy2019hac}
Andrew Levy, George Konidaris, Robert Platt, and Kate Saenko.
\newblock Learning multi-level hierarchies with hindsight.
\newblock In \emph{International Conference on Learning Representations}, 2019.

\bibitem[Li et~al.(2026)Li, Zhang, Luo, Yang, Wang, Han, Yu, Gao, Xue, Zhu,
  Shen, and Xu]{li2026lingbotva}
Lin Li, Qihang Zhang, Yiming Luo, Shuai Yang, Ruilin Wang, Fei Han, Mingrui Yu,
  Zelin Gao, Nan Xue, Xing Zhu, Yujun Shen, and Yinghao Xu.
\newblock Causal world modeling for robot control, 2026.
\newblock Version 2.

\bibitem[Li et~al.(2025)Li, Gao, Sadigh, and Song]{li2025uva}
Shuang Li, Yihuai Gao, Dorsa Sadigh, and Shuran Song.
\newblock Unified video action model.
\newblock In \emph{Robotics: Science and Systems}, 2025.

\bibitem[Lipman et~al.(2023)Lipman, Chen, Ben-Hamu, Nickel, and
  Le]{lipman2023flow}
Yaron Lipman, Ricky T.~Q. Chen, Heli Ben-Hamu, Maximilian Nickel, and Matt Le.
\newblock Flow matching for generative modeling.
\newblock In \emph{International Conference on Learning Representations}, 2023.

\bibitem[Liu et~al.(2023{\natexlab{a}})Liu, Zhu, Gao, Feng, Liu, Zhu, and
  Stone]{liu2023libero}
Bo Liu, Yifeng Zhu, Chongkai Gao, Yihao Feng, Qiang Liu, Yuke Zhu, and Peter
  Stone.
\newblock {LIBERO}: Benchmarking knowledge transfer for lifelong robot
  learning.
\newblock In \emph{Advances in Neural Information Processing Systems, Datasets
  and Benchmarks Track}, 2023{\natexlab{a}}.

\bibitem[Liu et~al.(2025)Liu, Liu, Liang, Li, Liu, Wang, Wan, Zhang, and
  Ouyang]{liu2025flowgrpo}
Jie Liu, Gongye Liu, Jiajun Liang, Yangguang Li, Jiaheng Liu, Xintao Wang,
  Pengfei Wan, Di Zhang, and Wanli Ouyang.
\newblock {Flow-GRPO}: Training flow matching models via online {RL}.
\newblock In \emph{Advances in Neural Information Processing Systems}, 2025.

\bibitem[Liu et~al.(2023{\natexlab{b}})Liu, Gong, and Liu]{liu2023rectified}
Xingchao Liu, Chengyue Gong, and Qiang Liu.
\newblock Flow straight and fast: Learning to generate and transfer data with
  rectified flow.
\newblock In \emph{International Conference on Learning Representations},
  2023{\natexlab{b}}.

\bibitem[Loshchilov and Hutter(2019)]{loshchilov2019adamw}
Ilya Loshchilov and Frank Hutter.
\newblock Decoupled weight decay regularization.
\newblock In \emph{International Conference on Learning Representations}, 2019.

\bibitem[McAllister et~al.(2026)McAllister, Ge, Yi, Kim, Weber, Choi, Feng, and
  Kanazawa]{mcallister2025fpo}
David McAllister, Songwei Ge, Brent Yi, Chung~Min Kim, Ethan Weber, Hongsuk
  Choi, Haiwen Feng, and Angjoo Kanazawa.
\newblock Flow matching policy gradients.
\newblock In \emph{International Conference on Learning Representations}, 2026.

\bibitem[Minsky(1961)]{minsky1961steps}
Marvin Minsky.
\newblock Steps toward artificial intelligence.
\newblock \emph{Proceedings of the IRE}, 49\penalty0 (1):\penalty0 8--30, 1961.

\bibitem[Mu et~al.(2025)Mu, Chen, Chen, Peng, Lan, Gao, Liang, Yu, Zou, Xu,
  Lin, Xie, Ding, and Luo]{mu2025robotwin}
Yao Mu, Tianxing Chen, Zanxin Chen, Shijia Peng, Zhiqian Lan, Zeyu Gao, Zhixuan
  Liang, Qiaojun Yu, Yude Zou, Mingkun Xu, Lunkai Lin, Zhiqiang Xie, Mingyu
  Ding, and Ping Luo.
\newblock {RoboTwin}: Dual-arm robot benchmark with generative digital twins.
\newblock In \emph{IEEE/CVF Conference on Computer Vision and Pattern
  Recognition}, pages 27649--27660, 2025.

\bibitem[Nachum et~al.(2018)Nachum, Gu, Lee, and Levine]{nachum2018hiro}
Ofir Nachum, Shixiang Gu, Honglak Lee, and Sergey Levine.
\newblock Data-efficient hierarchical reinforcement learning.
\newblock In \emph{Advances in Neural Information Processing Systems}, 2018.

\bibitem[Ng and Jordan(2000)]{ng2000pegasus}
Andrew~Y. Ng and Michael~I. Jordan.
\newblock {PEGASUS}: A policy search method for large {MDPs} and {POMDPs}.
\newblock In \emph{Conference on Uncertainty in Artificial Intelligence}, 2000.

\bibitem[Peng et~al.(2019)Peng, Kumar, Zhang, and Levine]{peng2019awr}
Xue~Bin Peng, Aviral Kumar, Grace Zhang, and Sergey Levine.
\newblock Advantage-weighted regression: Simple and scalable off-policy
  reinforcement learning, 2019.
\newblock Version 3.

\bibitem[Peters and Schaal(2007)]{peters2007rwr}
Jan Peters and Stefan Schaal.
\newblock Reinforcement learning by reward-weighted regression for operational
  space control.
\newblock In \emph{International Conference on Machine Learning}, pages
  745--750, 2007.

\bibitem[Peters et~al.(2010)Peters, M{\"u}lling, and Alt{\"u}n]{peters2010reps}
Jan Peters, Katharina M{\"u}lling, and Yasemin Alt{\"u}n.
\newblock Relative entropy policy search.
\newblock In \emph{AAAI Conference on Artificial Intelligence}, pages
  1607--1612, 2010.

\bibitem[Qian et~al.(2026)Qian, Chi, Qi, Li, Chen, and Zhang]{qian2026wamrl}
Zezhong Qian, Xiaowei Chi, Yu Qi, Haozhan Li, Zhi~Yang Chen, and Shanghang
  Zhang.
\newblock {WAM-RL}: World-action model reinforcement learning with
  reconstruction rewards and online video {SFT}, 2026.
\newblock Version 1.

\bibitem[Ren et~al.(2025)Ren, Lidard, Ankile, Simeonov, Agrawal, Majumdar,
  Burchfiel, Dai, and Simchowitz]{ren2024dppo}
Allen~Z. Ren, Justin Lidard, Lars~L. Ankile, Anthony Simeonov, Pulkit Agrawal,
  Anirudha Majumdar, Benjamin Burchfiel, Hongkai Dai, and Max Simchowitz.
\newblock Diffusion policy policy optimization.
\newblock In \emph{International Conference on Learning Representations}, 2025.

\bibitem[Schrittwieser et~al.(2020)Schrittwieser, Antonoglou, Hubert, Simonyan,
  Sifre, Schmitt, Guez, Lockhart, Hassabis, Graepel, Lillicrap, and
  Silver]{schrittwieser2020muzero}
Julian Schrittwieser, Ioannis Antonoglou, Thomas Hubert, Karen Simonyan,
  Laurent Sifre, Simon Schmitt, Arthur Guez, Edward Lockhart, Demis Hassabis,
  Thore Graepel, Timothy Lillicrap, and David Silver.
\newblock Mastering {Atari}, {Go}, chess and shogi by planning with a learned
  model.
\newblock \emph{Nature}, 588\penalty0 (7839):\penalty0 604--609, 2020.

\bibitem[Schulman et~al.(2015)Schulman, Levine, Moritz, Jordan, and
  Abbeel]{schulman2015trpo}
John Schulman, Sergey Levine, Philipp Moritz, Michael~I. Jordan, and Pieter
  Abbeel.
\newblock Trust region policy optimization.
\newblock In \emph{International Conference on Machine Learning}, pages
  1889--1897, 2015.

\bibitem[Schulman et~al.(2016)Schulman, Moritz, Levine, Jordan, and
  Abbeel]{schulman2016gae}
John Schulman, Philipp Moritz, Sergey Levine, Michael~I. Jordan, and Pieter
  Abbeel.
\newblock High-dimensional continuous control using generalized advantage
  estimation.
\newblock In \emph{International Conference on Learning Representations}, 2016.

\bibitem[Schulman et~al.(2017)Schulman, Wolski, Dhariwal, Radford, and
  Klimov]{schulman2017ppo}
John Schulman, Filip Wolski, Prafulla Dhariwal, Alec Radford, and Oleg Klimov.
\newblock Proximal policy optimization algorithms, 2017.

\bibitem[Searle et~al.(1992)Searle, Casella, and McCulloch]{searle1992variance}
Shayle~R. Searle, George Casella, and Charles~E. McCulloch.
\newblock \emph{Variance Components}.
\newblock Wiley, 1992.

\bibitem[Sutton and Barto(2018)]{sutton2018rl}
Richard~S. Sutton and Andrew~G. Barto.
\newblock \emph{Reinforcement Learning: An Introduction}.
\newblock MIT Press, 2nd edition, 2018.

\bibitem[Sutton et~al.(1999)Sutton, Precup, and Singh]{sutton1999options}
Richard~S. Sutton, Doina Precup, and Satinder Singh.
\newblock Between {MDPs} and semi-{MDPs}: A framework for temporal abstraction
  in reinforcement learning.
\newblock \emph{Artificial Intelligence}, 112\penalty0 (1--2):\penalty0
  181--211, 1999.

\bibitem[Sutton et~al.(2000)Sutton, McAllester, Singh, and
  Mansour]{sutton2000pg}
Richard~S. Sutton, David McAllester, Satinder Singh, and Yishay Mansour.
\newblock Policy gradient methods for reinforcement learning with function
  approximation.
\newblock In \emph{Advances in Neural Information Processing Systems}, 2000.

\bibitem[Thompson(1933)]{thompson1933}
William~R. Thompson.
\newblock On the likelihood that one unknown probability exceeds another in
  view of the evidence of two samples.
\newblock \emph{Biometrika}, 25\penalty0 (3/4):\penalty0 285--294, 1933.

\bibitem[Tian et~al.(2025)Tian, Yang, Zeng, Wang, Lin, Dong, and
  Pang]{tian2025seer}
Yang Tian, Sizhe Yang, Jia Zeng, Ping Wang, Dahua Lin, Hao Dong, and Jiangmiao
  Pang.
\newblock Predictive inverse dynamics models are scalable learners for robotic
  manipulation.
\newblock In \emph{International Conference on Learning Representations}, 2025.

\bibitem[Vezhnevets et~al.(2017)Vezhnevets, Osindero, Schaul, Heess, Jaderberg,
  Silver, and Kavukcuoglu]{vezhnevets2017fun}
Alexander~Sasha Vezhnevets, Simon Osindero, Tom Schaul, Nicolas Heess, Max
  Jaderberg, David Silver, and Koray Kavukcuoglu.
\newblock {FeUdal} networks for hierarchical reinforcement learning.
\newblock In \emph{International Conference on Machine Learning}, pages
  3540--3549, 2017.

\bibitem[Wang et~al.(2026)Wang, Liu, Deng, Liu, Liu, and Jia]{wang2026eva}
Ruixiang Wang, Qingming Liu, Yueci Deng, Guiliang Liu, Zhen Liu, and Kui Jia.
\newblock {EVA}: Aligning video world models with executable robot actions via
  inverse dynamics rewards, 2026.

\bibitem[Wei et~al.(2022)Wei, Wang, Schuurmans, Bosma, Ichter, Xia, Chi, Le,
  and Zhou]{wei2022cot}
Jason Wei, Xuezhi Wang, Dale Schuurmans, Maarten Bosma, Brian Ichter, Fei Xia,
  Ed Chi, Quoc~V. Le, and Denny Zhou.
\newblock Chain-of-thought prompting elicits reasoning in large language
  models.
\newblock In \emph{Advances in Neural Information Processing Systems}, pages
  24824--24837, 2022.

\bibitem[Williams(1992)]{williams1992reinforce}
Ronald~J. Williams.
\newblock Simple statistical gradient-following algorithms for connectionist
  reinforcement learning.
\newblock \emph{Machine Learning}, 8\penalty0 (3--4):\penalty0 229--256, 1992.

\bibitem[Wu et~al.(2024)Wu, Jing, Cheang, Chen, Xu, Li, Liu, Li, and
  Kong]{wu2024gr1}
Hongtao Wu, Ya Jing, Chilam Cheang, Guangzeng Chen, Jiafeng Xu, Xinghang Li,
  Minghuan Liu, Hang Li, and Tao Kong.
\newblock Unleashing large-scale video generative pre-training for visual robot
  manipulation.
\newblock In \emph{International Conference on Learning Representations}, 2024.

\bibitem[Xu et~al.(2026)Xu, Su, Lin, Yue, Hu, Jin, and Liu]{xu2026r2wam}
Ruiyan Xu, Haisheng Su, Sixu Lin, Zhaokun Yue, Chengming Hu, Xin Jin, and
  Guiliang Liu.
\newblock {$R^2$-WAM}: Repair-and-reject post-training for world action models,
  2026.

\bibitem[Yang et~al.(2024)Yang, Du, Ghasemipour, Tompson, Kaelbling,
  Schuurmans, and Abbeel]{yang2024unisim}
Sherry Yang, Yilun Du, Seyed Kamyar~Seyed Ghasemipour, Jonathan Tompson,
  Leslie~Pack Kaelbling, Dale Schuurmans, and Pieter Abbeel.
\newblock Learning interactive real-world simulators.
\newblock In \emph{International Conference on Learning Representations}, 2024.

\bibitem[Ye et~al.(2026{\natexlab{a}})Ye, Ke, Wang, Chen, Ni, Zhao, Wang, Zhu,
  Xie, and Zhang]{ye2026halowa}
Angen Ye, Weijie Ke, Xiaofeng Wang, Xinze Chen, Chaojun Ni, Guosheng Zhao,
  Boyuan Wang, Zheng Zhu, Junjie Xie, and Dapeng Zhang.
\newblock {HALO-WA}: Hybrid-attention latent-guided online reinforcement
  learning for world-action models, 2026{\natexlab{a}}.
\newblock Version 1; official implementation commit
  611008193fd3438bf99cc8f8377858fbdfcb9555.

\bibitem[Ye et~al.(2026{\natexlab{b}})Ye, Ge, Zheng, Gao, Yu, Kurian, Indupuru,
  Tan, Zhu, Xiang, Malik, Lee, Liang, Ranawaka, Gu, Xu, Wang, Hu, Narayan,
  Bjorck, Wang, Kim, Niu, Zheng, Xie, Wu, Wang, Julian, Xu, Du, Chebotar, Reed,
  Kautz, Zhu, Fan, and Jang]{ye2026dreamzero}
Seonghyeon Ye, Yunhao Ge, Kaiyuan Zheng, Shenyuan Gao, Sihyun Yu, George
  Kurian, Suneel Indupuru, You~Liang Tan, Chuning Zhu, Jiannan Xiang, Ayaan
  Malik, Kyungmin Lee, William Liang, Nadun Ranawaka, Jiasheng Gu, Yinzhen Xu,
  Guanzhi Wang, Fengyuan Hu, Avnish Narayan, Johan Bjorck, Jing Wang, Gwanghyun
  Kim, Dantong Niu, Ruijie Zheng, Yuqi Xie, Jimmy Wu, Qi Wang, Ryan Julian,
  Danfei Xu, Yilun Du, Yevgen Chebotar, Scott Reed, Jan Kautz, Yuke Zhu,
  Linxi~{Jim} Fan, and Joel Jang.
\newblock World action models are zero-shot policies, 2026{\natexlab{b}}.
\newblock Version 1; the present study uses a DROID-compatible checkpoint in
  project simulation.

\bibitem[Zhang et~al.(2025)Zhang, Yu, Su, and Wang]{zhang2025reinflow}
Tonghe Zhang, Chao Yu, Sichang Su, and Yu Wang.
\newblock {ReinFlow}: Fine-tuning flow matching policy with online
  reinforcement learning.
\newblock In \emph{Advances in Neural Information Processing Systems}, 2025.

\bibitem[Zhao et~al.(2026)Zhao, Jiang, Shi, Liu, Huang, Su, Sui, and
  Wang]{zhao2026faster}
Weiheng Zhao, Haoyi Jiang, Xin Shi, Liu Liu, Fan Huang, Zhizhong Su, Wei Sui,
  and Xinggang Wang.
\newblock {Faster-WAM}: Efficient inference-time future conditioning for robust
  world action models, 2026.

\bibitem[Zhou et~al.(2025)Zhou, Xu, Tie, Chen, Zhang, Chu, Zhou, and
  Sun]{zhou2025liberopro}
Xueyang Zhou, Yangming Xu, Guiyao Tie, Yongchao Chen, Guowen Zhang, Duanfeng
  Chu, Pan Zhou, and Lichao Sun.
\newblock {LIBERO-PRO}: Towards robust and fair evaluation of
  vision-language-action models beyond memorization, 2025.
\newblock Version 1; evaluated assets from official Zxy-MLlab/LIBERO-PRO commit
  eafdb809426b13153aa1e4c42d6601844217dfec, not LIBERO-Pro2.0.

\end{thebibliography}
}

\clearpage
\appendix

\section{Extended related work}
\label{sec:supp-related}

\paragraph{Reinforcement learning for generative policies.}
Diffusion and flow policies can be optimized with policy gradients through stochastic denoising~\cite{ren2024dppo,zhang2025reinflow,chen2025pirl}, PPO-style surrogates~\cite{schulman2017ppo}, or ratios built from flow-matching losses~\cite{mcallister2025fpo}. The same tools fine-tune diffusion and flow image generators toward a reward~\cite{black2024ddpo,fan2023dpok,liu2025flowgrpo}, and EVA applies them to the video generator of a WAM~\cite{wang2026eva}. These methods improve a single generator; we use PPO and FPO as baselines on the same backbone. Our updates instead follow the reweight-then-project template of reward-weighted regression~\cite{peters2007rwr}, relative entropy policy search~\cite{peters2010reps}, MPO~\cite{abdolmaleki2018mpo} and advantage-weighted regression~\cite{peng2019awr}, realized with flow matching~\cite{lipman2023flow,liu2023rectified,albergo2023interpolants} and applied separately to the two levels of a factorized policy.

\paragraph{Hierarchical policies and credit assignment.}
Hierarchical reinforcement learning separates a high-level choice from the low-level behavior it conditions, whether the choice is a subgoal set by a higher-level manager~\cite{dayan1992feudal,vezhnevets2017fun,levy2019hac}, a temporally extended option~\cite{sutton1999options,bacon2017optioncritic} or a latent variable that shapes a lower policy~\cite{haarnoja2018latent}. A WAM has the same structure within a single decision: the generated future plays the role of a high-level choice made in a rich visual space, and the Actor executes it. Two familiar lessons carry over. Credit must be assigned to each contributor separately, for which counterfactual baselines that marginalize one decision while holding the others fixed are a standard device~\cite{foerster2018coma}, and counterfactual and hindsight reasoning about alternative choices can sharpen credit further~\cite{buesing2019woulda,harutyunyan2019hca}; and the levels co-adapt, since changes in one alter the meaning of experience gathered for the other~\cite{nachum2018hiro}, so they cannot be improved in isolation. Our formulation makes both lessons explicit for world--action models.

\paragraph{Restored states and common random numbers.}
Comparing alternatives from the same state with shared randomness is a classical way to reduce the variance of such comparisons. In simulation it is the method of common random numbers~\cite{glasserman1992crn}; PEGASUS turns policy search into the comparison of policies on fixed random scenarios~\cite{ng2000pegasus}; and the vine procedure of TRPO branches several actions from states reached by trunk trajectories, using common random numbers across the branches~\cite{schulman2015trpo}. Restoring simulator states to return to promising situations is likewise central to Go-Explore~\cite{ecoffet2021goexplore}. \method applies the same device one level up: it branches generated futures rather than actions, and shares the Actor's noise across them so that the comparison isolates the value of the future.

\paragraph{Positioning.} \Cref{tab:supp-compare} summarizes how post-training methods for WAMs treat the two levels. \method is the only one that credits the World by executing its own candidate futures and couples the World and Actor updates.

\begin{table*}[t]
  \centering\footnotesize
  \setlength{\tabcolsep}{3.5pt}
  \caption{How post-training methods for WAMs treat the World and the Actor.}
  \label{tab:supp-compare}
  \begin{tabular}{lp{4.6cm}p{4.9cm}c}
    \toprule
    Method & World & Actor & World credited by execution of its futures \\
    \midrule
    PPO~\cite{schulman2017ppo}, FPO~\cite{mcallister2025fpo} & frozen & task return & \\
    HALO-WA~\cite{ye2026halowa} & frozen & actor--critic adapter refining action chunks & \\
    AIM~\cite{fan2026aim} & frozen (with value-map head) & value-map and task-success rewards & \\
    WAM-RL~\cite{qian2026wamrl} & fitted to successful rollouts & consistency of imagined and executed observations & \\
    VAMPO~\cite{ge2026vampo} & consistency with expert visual dynamics & trained after the World & \\
    EVA~\cite{wang2026eva} & smoothness and embodiment limits of decoded actions & frozen inverse dynamics model & \\
    $R^2$-WAM~\cite{xu2026r2wam} & video--action consistency repair & rejects actions whose imagined progress falls short of demonstrations & \\
    \midrule
    \rowcolor{oursrow}\method (ours) & execution credit with grounding and reference & return-weighted, on experience refreshed under the new World & \checkmark \\
    \bottomrule
  \end{tabular}
\end{table*}

\section{Notation}
\label{sec:supp-notation}

\Cref{tab:supp-notation} lists the symbols used in the main text and in these appendices.

\begin{table}[h]
  \centering\footnotesize
  \setlength{\tabcolsep}{2pt}
  \caption{Notation.}
  \label{tab:supp-notation}
  \begin{tabular}{lp{5.0cm}}
    \toprule
    $h$ & observation history and instruction at a decision \\
    $z$, $a$ & generated future (video or latent) and action chunk \\
    $p_\phi(z\mid h)$, $\pi_\theta(a\mid h,z)$ & World and Actor; $\phi$, $\theta$ are their adapter weights \\
    $\rho_{\phi,\theta}$ & the WAM as a two-step policy, $p_\phi\,\pi_\theta$ \\
    $Q$, $V_W$, $V$ & values of $(h,z,a)$, of $(h,z)$ under the current Actor, and of $h$ \\
    $A_W$, $A_A$ & value of the future, $V_W-V$, and of the action given the future, $Q-V_W$ \\
    $K$, $z_{1:K}$ & number of candidate futures sampled at a root, and the candidates \\
    $\hat V_i$ & estimated value of candidate $i$ from its executions \\
    $\mu$, $\hat q$, $w$ & sampling distribution, tilted distribution, and weights $w_i=\hat q_i/\mu_i$ \\
    $\tau$, $\kappa$ & tilt temperature and reliability threshold \\
    $\ell_\phi$, $\ell_\theta$ & flow-matching losses of World and Actor \\
    $\lambda_g$, $\lambda_r$, $\lambda_b$ & weights of grounding, reference and demonstration anchor \\
    $\mathcal H_c$, $\mathcal D$, $\mathcal D_{\phi'}$ & credited histories, observed futures of training rollouts, and refreshed experience \\
    $w_A$ & return weight of an Actor sample \\
    \bottomrule
  \end{tabular}
\end{table}

\section{Derivations}
\label{sec:supp-deriv}

\paragraph{Two-level advantage and policy gradient.} Consider one decision at history $h$, with $z\sim p_\phi(\cdot\mid h)$, $a\sim\pi_\theta(\cdot\mid h,z)$ and return $R$, and let $Q$, $V_W$ and $V$ be defined as in \cref{sec:two-step}. Both parts of \cref{eq:split} have zero mean under the level that produces them:
\begin{equation}
\begin{aligned}
  \E_{z\sim p_\phi}\big[A_W(h,z)\big]&=\E_{z}\big[V_W(h,z)\big]-V(h)=0,\\
  \E_{a\sim\pi_\theta}\big[A_A(h,z,a)\big]&=V_W(h,z)-V_W(h,z)=0 .
\end{aligned}
\end{equation}
Because $\rho_{\phi,\theta}=p_\phi\,\pi_\theta$, the score splits as $\nabla\log\rho=\nabla_\phi\log p_\phi(z\mid h)+\nabla_\theta\log\pi_\theta(a\mid h,z)$, and the World parameters do not enter $\pi_\theta$. Hence
\begin{equation}
\begin{aligned}
  \nabla_\phi J&=\E_{z,a}\big[\nabla_\phi\log p_\phi(z\mid h)\,Q\big]\\
  &=\E_{z}\big[\nabla_\phi\log p_\phi(z\mid h)\,\E_a[Q\mid h,z]\big]\\
  &=\E_{z}\big[\nabla_\phi\log p_\phi(z\mid h)\,V_W(h,z)\big].
\end{aligned}
\end{equation}
Since $\E_z[\nabla_\phi\log p_\phi(z\mid h)]=\nabla_\phi\sum_z p_\phi(z\mid h)=0$, subtracting the baseline $V(h)$ leaves the expectation unchanged and gives the first line of \cref{eq:pg}. In the same way, $\nabla_\theta J=\E[\nabla_\theta\log\pi_\theta(a\mid h,z)\,Q]$, and $\E_a[\nabla_\theta\log\pi_\theta(a\mid h,z)\mid h,z]=0$ allows the baseline $V_W(h,z)$, which gives the second line. With several decisions per episode, the policy-gradient theorem applied to the factorized policy at every step yields the same expressions at each visited decision, with $Q$ the expected reward-to-go and expectations over the decisions visited by $\rho_{\phi,\theta}$.

\paragraph{Why full returns are a noisy signal for the World.} The return $G$ of an episode is an unbiased estimate of $V_W(h,z)$ for the future $z$ it followed, but its conditional variance decomposes as
\begin{equation}
\begin{aligned}
  \mathrm{Var}(G\mid h,z)={}&\E_a\big[\mathrm{Var}(G\mid h,z,a)\big]\\
  &+\mathrm{Var}_a\big(Q(h,z,a)\mid h,z\big).
\end{aligned}
\end{equation}
The second term is the variation caused by the actions taken under the future, on which $A_W$ does not depend. Comparing candidate futures from the same history under shared Actor noise draws subjects the candidates to the same draws, which reduces the part of this variation that differs between them.

\paragraph{Closed form of the tilt.} The improved distribution of \cref{eq:tilt} solves $\max_q\ \langle q,\hat V\rangle-\tau\,\KL(q\,\|\,\mu)$ over the probability simplex. Stationarity of the Lagrangian gives $\log(q_i/\mu_i)=\hat V_i/\tau+\text{const}$, which is the closed form. Since $q=\mu$ is feasible with objective value $\langle\mu,\hat V\rangle$, the optimum satisfies $\langle\hat q,\hat V\rangle-\tau\,\KL(\hat q\,\|\,\mu)\ge\langle\mu,\hat V\rangle$, which is the inequality in \cref{eq:tilt}.

\section{Idealized analysis of the World update}
\label{sec:supp-bound}

\Cref{eq:tilt} guarantees improvement of the finite reweighting objective. Let $\tilde q$ be the distribution that the updated World induces on the $K$ candidates at a history, with all later decisions held fixed. If $\|\hat V-V\|_\infty\le\epsilon$, $|V_i|\le R_{\max}$ and $\mathrm{TV}(\tilde q,\hat q)\le\delta$, then
\begin{equation}
  \langle\tilde q-\mu,V\rangle\ \ge\ \tau\KL(\hat q\|\mu)-2\epsilon-2R_{\max}\delta .
  \label{eq:bound}
\end{equation}
The bound makes the two ways a World update can fail explicit: unreliable credit ($\epsilon$) and imperfect projection ($\delta$). The first is why credit is sought at the margin of success and gated by its reliability (\cref{sec:credit}); the second is why World steps are small, grounded and followed by Actor alignment. The statement concerns a single decision among the candidates, with later decisions and the distribution of histories held fixed. Whether the policy as a whole improves depends on the Actor learning to execute the new futures, which is what the refresh-and-align step provides and what our experiments test.

\section{Implementation details}
\label{sec:supp-impl}

\Cref{alg:supp-method} gives one round of \method in pseudocode.

\begin{algorithm}[h]
\caption{One round of \method}
\label{alg:supp-method}
\begin{algorithmic}[1]
\Require WAM $(\phi,\theta)$, TRAIN scenes, demonstrations
\State Roll out $(\phi,\theta)$; select roots $\mathcal H$ with mixed outcomes
\For{each root $h\in\mathcal H$}
  \State Restore $h$; sample futures $z_{1:K}\sim p_\phi(\cdot\mid h)$
  \State Execute each $z_i$ with shared Actor noise
  \State Add draws where candidates disagree
  \State If reliable, compute $\hat q$ by \cref{eq:tilt}
\EndFor
\State Update World: a fixed number of steps on $\mathcal L_W\to\phi'$, $\theta$ frozen
\State Refresh: roll out $(\phi',\theta)$ to collect $\mathcal D_{\phi'}$
\State Align Actor: a fixed number of steps on $\mathcal L_A\to\theta'$, $\phi'$ frozen
\State \Return $(\phi',\theta')$
\end{algorithmic}
\end{algorithm}

\paragraph{Model and parameterization.} All experiments on RoboTwin start from the official LingBot-VA RoboTwin checkpoint~\cite{li2026lingbotva}. The shared transformer is frozen; World and Actor each receive a rank-4 LoRA adapter ($\alpha=4$) on the query and value projections of every block, so that a World update and an Actor update touch disjoint parameters. \Cref{tab:supp-hparams} summarizes all hyperparameters. Post-training changes only the weights of the two adapters, so inference with a model post-trained by \method uses the same architecture, number of denoising steps and cost as the original model, with no test-time search. Inference uses the native setting: 25 World and 50 Action denoising steps with guidance 5 and 1, and the native episode horizons (400 control steps for move-stapler and turn-switch, 700 for can-to-basket, 900 for hanging-mug).

\begin{table}[h]
  \centering\footnotesize
  \setlength{\tabcolsep}{3pt}
  \caption{Hyperparameters of \method, shared by all RoboTwin tasks.}
  \label{tab:supp-hparams}
  \begin{tabular}{p{3.3cm}p{4.1cm}}
    \toprule
    \multicolumn{2}{l}{\textit{Parameterization and inference}} \\
    LoRA adapters~\cite{hu2022lora} (World, Actor) & rank 4, $\alpha=4$, on query and value \\
    Denoising steps (World / Action) & 25 / 50 \\
    Guidance (World / Action) & 5 / 1 \\
    \midrule
    \multicolumn{2}{l}{\textit{Execution credit}} \\
    Two-candidate configuration & $K=2$, 2 shared Actor draws per candidate \\
    Full estimator & $K=4$, 1 draw (+2 adaptive); roots at 0.45 and 0.7 of the episode \\
    Reliability gate & $\kappa=0.9$, $\mathrm{Beta}(1,1)$ posteriors \\
    Tilt & $\tau=0.5$, uniform $\mu$ \\
    \midrule
    \multicolumn{2}{l}{\textit{World update}} \\
    Steps, learning rate & 50, $3\times10^{-6}$ \\
    Coefficients (credit, $\lambda_g$, $\lambda_r$) & 1, 1, 1 \\
    \midrule
    \multicolumn{2}{l}{\textit{Refresh and Actor update}} \\
    Refreshed episodes & 32 (8 TRAIN scenes $\times$ 4 rollouts) \\
    Steps, learning rate & 10, $10^{-5}$ \\
    $w_A$ & temperature 0.5, clipped to $[0.1,10]$ \\
    Demonstration anchor & 50 demonstrations, $\lambda_b=0.5$ \\
    \midrule
    Optimizer & AdamW~\cite{loshchilov2019adamw}, gradient-norm clipping 1.0 \\
    \bottomrule
  \end{tabular}
\end{table}

\paragraph{Execution credit.} Both configurations use a uniform sampling distribution over candidates and temperature $\tau=0.5$ in \cref{eq:tilt}.
\begin{itemize}
  \item \emph{Two-candidate configuration} (can-to-basket, hanging-mug, move-stapler and shifted turn-switch in \cref{tab:main}): one root per TRAIN scene, on one of its rollouts at a fixed early decision, $K=2$ candidates and $M=2$ shared Actor draws per candidate. A history is credited whenever its candidates' mean returns differ.
  \item \emph{Full estimator} (all other tasks): roots only in TRAIN scenes with mixed outcomes, placed at 0.45 and 0.7 of the median length of successful TRAIN episodes, $K=4$ candidates with one Actor draw each. Where first draws disagree, two further draws are spent on one succeeding and one failing candidate. A root is credited if, under independent $\mathrm{Beta}(1,1)$ posteriors, the probability that its best candidate outperforms its worst is at least $\kappa=0.9$; credited candidates enter \cref{eq:tilt} with their posterior means. The total credit budget is at most twice that of the two-candidate configuration.
\end{itemize}

\paragraph{World update.} 50 optimizer steps at learning rate $3\times10^{-6}$ on \cref{eq:world}, with unit coefficients on the credit, grounding and reference terms. When no root is credited, the credit term is absent and the update consists of grounding and reference only.

\paragraph{Refresh and Actor update.} Refreshed experience consists of 32 complete episodes, four rollouts in each of the eight TRAIN scenes, collected with the updated World and the current Actor. The Actor is trained for 10 steps at learning rate $10^{-5}$ on \cref{eq:actor}. $w_A$ is the leave-one-out return advantage within a scene's episodes, exponentiated with temperature 0.5, clipped to $[0.1,10]$ and normalized over the 32 episodes. The anchor uses 50 demonstrations with $\lambda_b=0.5$. On can-to-basket, hanging-mug and move-stapler both methods weight all episodes. For the remaining tasks, each method's Actor objective is chosen by the same rule on development scenes; this selects dropping scenes whose episodes all succeed or all fail for Actor-only and keeping all episodes for \method.

\paragraph{Baselines.} All baselines start from the same checkpoint and use the same TRAIN scenes as \method.
\begin{itemize}
  \item \emph{Actor-only} applies the Actor update above to 32 episodes collected with the original World.
  \item \emph{Flow-SDE PPO} and \emph{FPO} train the Actor adapter with the World fixed. A shared pool of 32 episodes, four rollouts in each TRAIN scene, is collected with stochastic Action sampling (SDE noise level 0.5), which provides the action likelihoods that PPO requires. Each method makes one complete pass over the recorded decisions in minibatches of four (219 updates on hanging-mug, 87 on can-to-basket, 64 on move-stapler), with Actor learning rate $10^{-6}$, a critic trained at $10^{-3}$, clipping 0.2, $\gamma=0.99$, GAE~\cite{schulman2016gae} $\lambda=0.95$ and the same demonstration anchor as \method. PPO uses the SDE likelihood ratio; FPO replaces it with the ratio of flow-matching losses, estimated with four Monte Carlo samples.
  \item \emph{WAM-RL} fits the World to the successful episodes of the same pool for 50 steps, collects 32 episodes under the updated World, and trains the Actor for one complete pass with PPO on its reconstruction reward, the consistency between imagined and executed observations.
\end{itemize}
Seen from \method, the baselines differ in which level is trained and with which signal. Actor-only training is \method without the World update; PPO and FPO also keep the World fixed and train the Actor with different policy-gradient estimators; WAM-RL updates both levels, but trains the World toward successful videos rather than by the execution of its own futures, and the Actor toward consistency with the imagined video rather than toward task return.

\paragraph{Hardware and evaluation.} Experiments run on NVIDIA RTX~4090 (24\,GB) and A800 (80\,GB) GPUs; within each task, all methods are trained and evaluated on the same GPU type. Every method is evaluated on the same 20 held-out, expert-solvable scenes per task, one episode per scene. For the 50-scene evaluations, each task receives 30 further held-out, expert-solvable scenes, shared by all methods. Because all methods are evaluated on the same scenes, we report paired scene-level wins and losses and test them with a two-sided sign test on the scenes where two methods disagree.

\section{Tasks and settings}
\label{sec:supp-tasks}

\Cref{tab:supp-tasks} and \cref{fig:supp-tasks} describe the RoboTwin~2.0 tasks, following the benchmark's own task instructions; success is determined by its native checker. All RoboTwin experiments use the Hard setting, with cluttered tables and randomized textures and lighting; evaluation scenes use held-out background textures. Each task has eight TRAIN scenes, on which every method collects four rollouts, and 20 held-out, expert-solvable evaluation scenes disjoint from TRAIN.

\begin{table}[h]
  \centering\footnotesize
  \setlength{\tabcolsep}{3pt}
  \caption{Tasks (horizon in control steps). Object-to-basket is used with FasterWAM at its native horizon.}
  \label{tab:supp-tasks}
  \begin{tabular}{p{2.0cm}p{4.6cm}c}
    \toprule
    Task & Instruction & Horizon \\
    \midrule
    can-to-basket & pick up the can, put it into the basket, and lift the basket with the other arm & 700 \\
    hanging-mug & pick up the mug, reorient it, and hang it on the rack with the other arm & 900 \\
    move-stapler & move the stapler onto a colored mat & 400 \\
    turn-switch & press the switch & 400 \\
    press-stapler & press the stapler with one arm & 400 \\
    object-to-basket & put the object into the basket, then grab the basket and move it & -- \\
    \bottomrule
  \end{tabular}
\end{table}

\begin{figure*}[t]
  \centering
  \setlength{\tabcolsep}{1.5pt}
  \begin{tabular}{@{}r*{6}{>{\centering\arraybackslash}p{0.155\textwidth}}@{}}
    & \small can-to-basket & \small hanging-mug & \small move-stapler & \small turn-switch & \small press-stapler & \small object-to-basket \\
    \rotatebox{90}{\small\quad start} & \includegraphics[width=\linewidth]{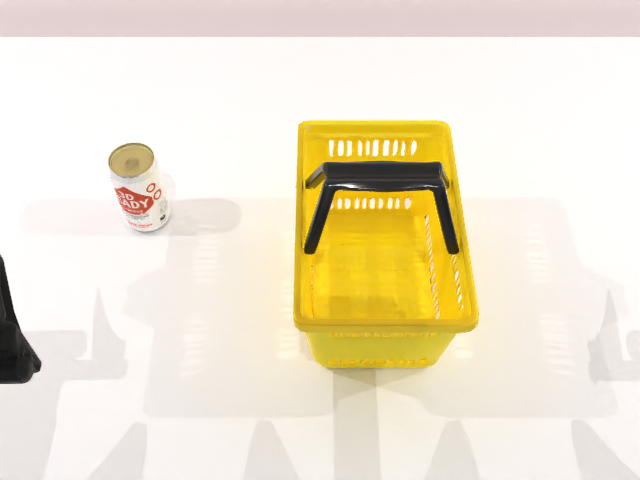} & \includegraphics[width=\linewidth]{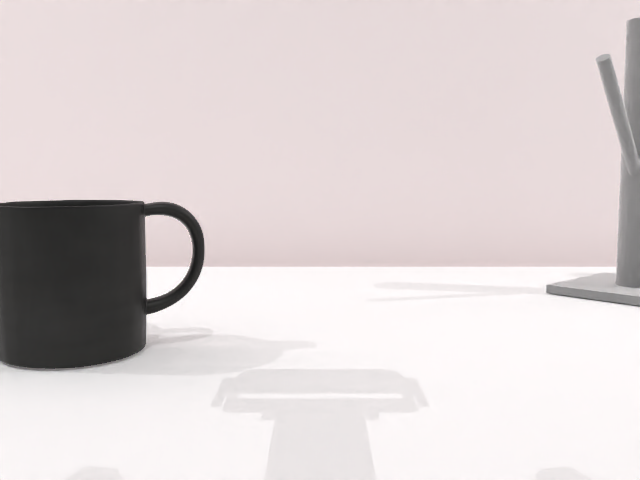} & \includegraphics[width=\linewidth]{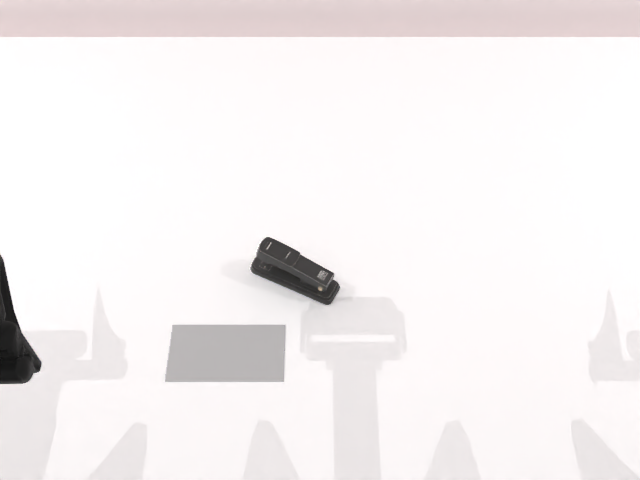} & \includegraphics[width=\linewidth]{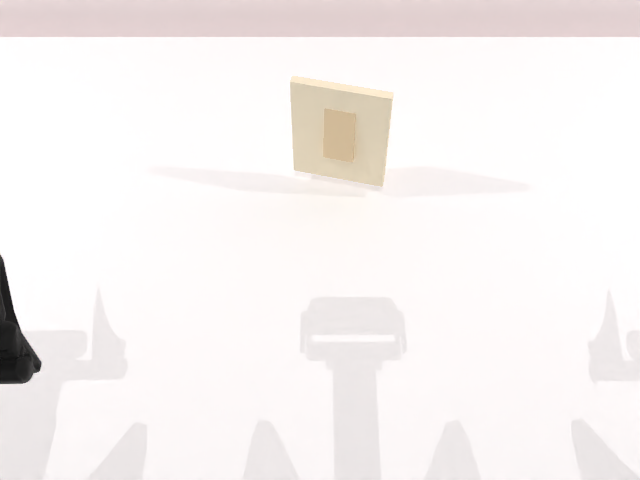} & \includegraphics[width=\linewidth]{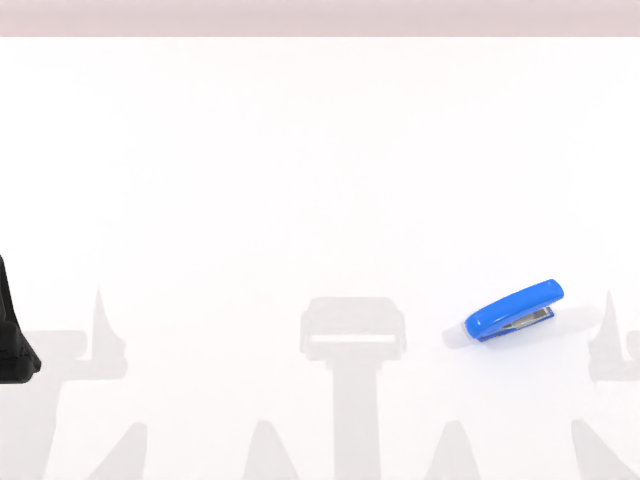} & \includegraphics[width=\linewidth]{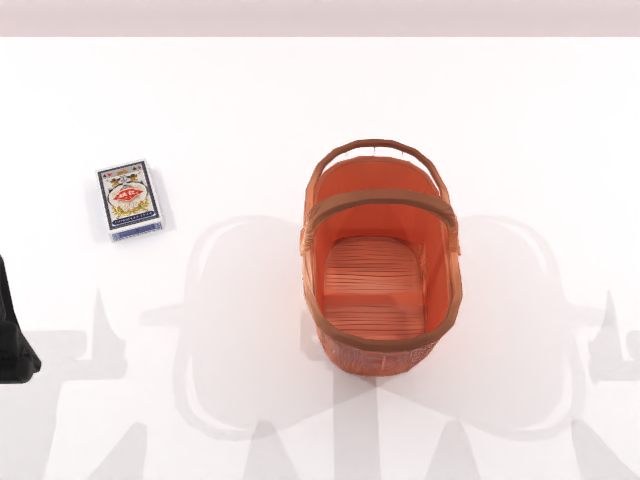} \\
    \rotatebox{90}{\small\quad end} & \includegraphics[width=\linewidth]{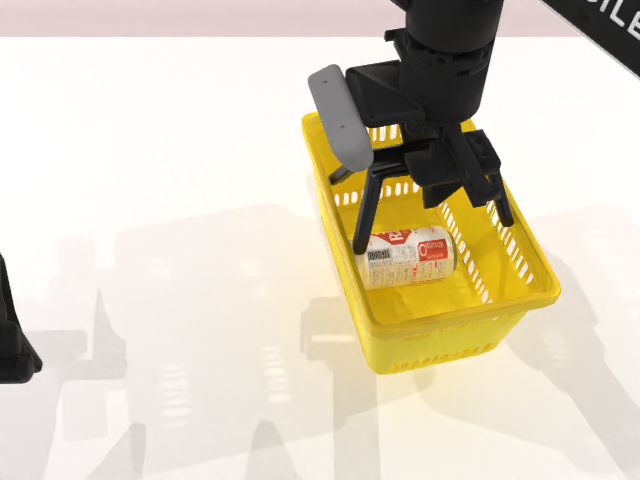} & \includegraphics[width=\linewidth]{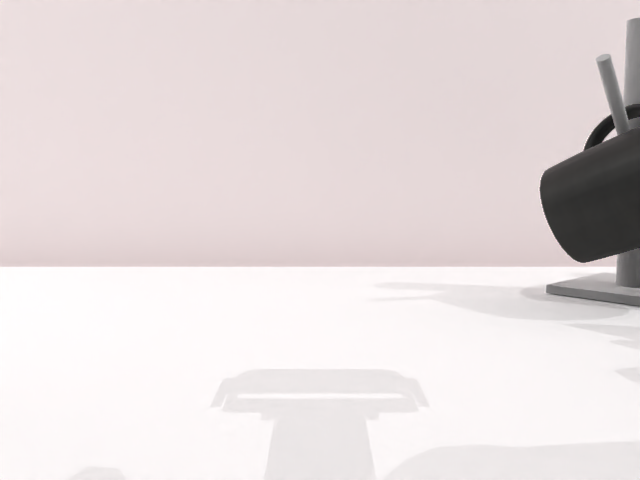} & \includegraphics[width=\linewidth]{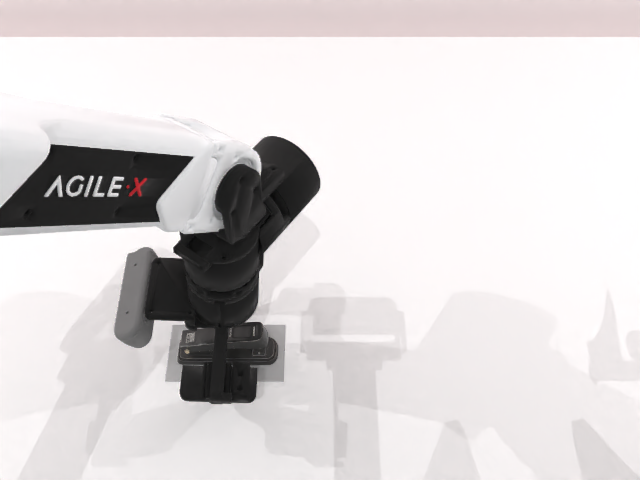} & \includegraphics[width=\linewidth]{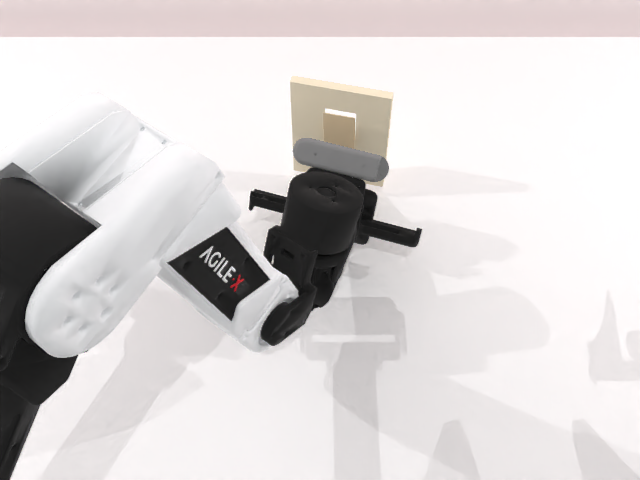} & \includegraphics[width=\linewidth]{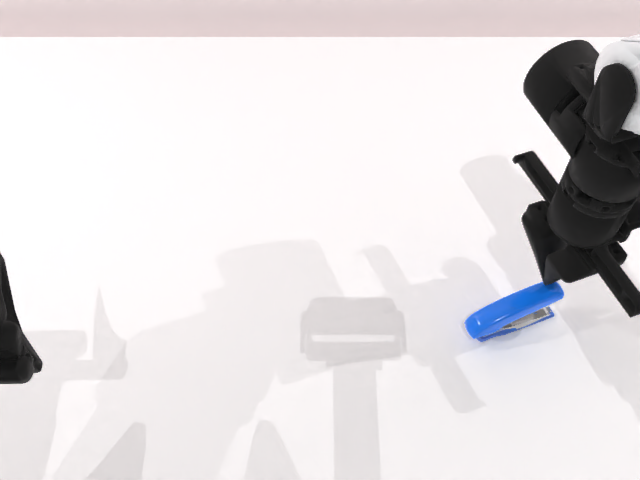} & \includegraphics[width=\linewidth]{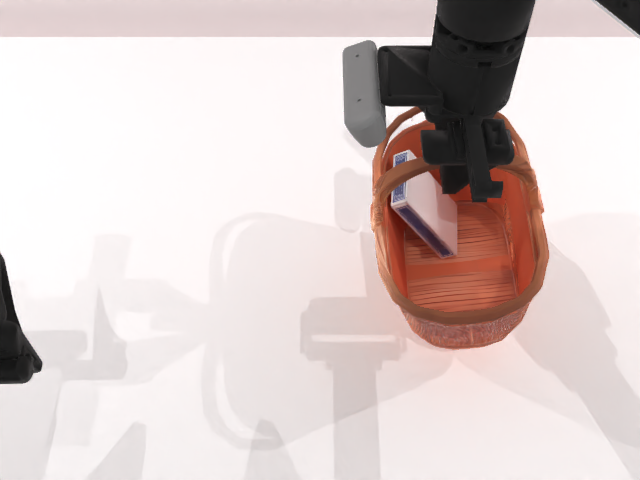} \\
  \end{tabular}
  \caption{RoboTwin tasks used in our experiments, shown in a clean scene for visibility: initial state (top) and the end of a successful expert episode (bottom). Experiments use the randomized Hard setting.}
  \label{fig:supp-tasks}
\end{figure*}

\paragraph{Deployment shifts.} The table-shift tasks move the table at deployment by 8\,cm (press-stapler) or 15\,cm (turn-switch) along the $y$-axis of the workspace. Evaluation scenes remain expert-solvable under the shift.

\paragraph{Generality settings.} FasterWAM~\cite{zhao2026faster} is post-trained on object-to-basket in the same RoboTwin setting, with the two-candidate configuration. On LIBERO, LingBot-VA is post-trained on a long-horizon task whose objects are displaced toward the swap positions of LIBERO-PRO.

\section{Statistical analysis}
\label{sec:supp-stats}

Following recommended practice for reporting reinforcement learning results with interval estimates~\cite{henderson2018matters,agarwal2021precipice}, and because all methods are evaluated on the same scenes, we analyse the comparison with Actor-only training at the level of paired scenes. For each comparison, \cref{tab:supp-stats} reports the paired wins and losses, the difference in success rate with a 95\% confidence interval from a bootstrap over paired scenes~\cite{efron1979bootstrap} (20{,}000 resamples), and a two-sided sign test~\cite{dixon1946sign} on the scenes where the two methods disagree. For the four training runs on hanging-mug, which share their 50 evaluation scenes, the scene is the unit: each scene is resampled together with all four of its runs, and it counts as a win when \method succeeds in more of the four runs than Actor-only training. In every comparison the confidence interval lies above zero.

\begin{table}[h]
  \centering\footnotesize
  \setlength{\tabcolsep}{2.5pt}
  \caption{Paired comparison of \method with Actor-only training. $\Delta$: difference in success rate (percentage points) with 95\% bootstrap confidence interval.}
  \label{tab:supp-stats}
  \begin{tabular}{p{2.9cm}cccc}
    \toprule
    Comparison & Pairs & W/L & $\Delta$ [95\% CI] & $p$ \\
    \midrule
    Four nominal tasks, 20 scenes each (\cref{tab:main}) & 80 & 21/7 & $+17.5$ [5.0, 30.0] & 0.013 \\
    Four nominal tasks, 50 scenes each (\cref{tab:supp-50}) & 200 & 37/19 & $+9.0$ [1.5, 16.0] & 0.022 \\
    Hanging-mug, four training runs, 50 scenes (\cref{tab:supp-runs}) & 50 & 17/5 & $+8.0$ [3.0, 13.5] & 0.017 \\
    \bottomrule
  \end{tabular}
\end{table}

The same holds for the mechanism measurement of \cref{sec:exp-credit}: across the histories whose outcome is still open, the success rate of the futures sampled by the World varies with a standard deviation of 21 percentage points, with a 95\% confidence interval of 14--27 from a bootstrap over histories, against an average of 0.00 when draws are shuffled among futures (\cref{sec:supp-credit}).

\section{Multiple training runs and 50-scene evaluation}
\label{sec:supp-runs}

\Cref{tab:supp-runs} lists four training runs on hanging-mug, each evaluated on the same 50 scenes. \method succeeds in 33.5\%$\pm$4.4 of episodes against 25.5\%$\pm$4.4 for Actor-only (Base 28\%). The advantage is consistent across runs: \method is ahead in three of the four, none of its runs falls below the pretrained policy while two Actor-only runs do, and three of its four runs exceed every Actor-only run. It is also consistent across scenes: summed over the four runs, \method succeeds more often than Actor-only training on 17 scenes and less often on 5 (two-sided sign test $p\approx0.02$), and the scene-level bootstrap interval for the difference, $+8.0$ points [3.0, 13.5], lies above zero (\cref{tab:supp-stats}).

\begin{table}[h]
  \centering\footnotesize
  \setlength{\tabcolsep}{3.5pt}
  \caption{Hanging-mug successes on 50 scenes for each of four training runs.}
  \label{tab:supp-runs}
  \begin{tabular}{llcc}
    \toprule
    Task (scenes) & Method & Runs & Mean \\
    \midrule
    hanging-mug (50) & \method & 19, 16, 18, 14 & 16.75 \\
                     & Actor-only & 12, 10, 14, 15 & 12.75 \\
                     & Base & 14 & 14 \\
    \bottomrule
  \end{tabular}
\end{table}

\paragraph{Evaluation on 50 scenes.} To reduce evaluation noise, we evaluate the checkpoints of \cref{tab:main} on 30 further held-out, expert-solvable scenes for every nominal task, so that each task is evaluated on 50 scenes (\cref{tab:supp-50}). \method exceeds Actor-only training on all four tasks, with a mean of 62.5\% against 53.5\%; the paired analysis is in \cref{tab:supp-stats}.

\begin{table}[h]
  \centering\footnotesize
  \setlength{\tabcolsep}{4pt}
  \caption{Nominal tasks evaluated on 50 scenes. Success rate (\%).}
  \label{tab:supp-50}
  \begin{tabular}{lcc}
    \toprule
    Task (50 scenes) & Actor-only & \method \\
    \midrule
    can-to-basket & 68 & \textbf{84} \\
    hanging-mug & 24 & \textbf{38} \\
    move-stapler & 58 & \textbf{60} \\
    turn-switch & 64 & \textbf{68} \\
    \midrule
    Mean & 53.5 & \textbf{62.5} \\
    \bottomrule
  \end{tabular}
\end{table}

\section{Qualitative comparison}
\label{sec:supp-qual}

\begin{figure*}[t]
  \centering
  \setlength{\tabcolsep}{1pt}
  \begin{tabular}{@{}c*{6}{>{\centering\arraybackslash}p{0.155\textwidth}}@{}}
    \rotatebox{90}{\scriptsize\parbox{1.55cm}{\centering hanging-mug, \method}} & \includegraphics[width=\linewidth]{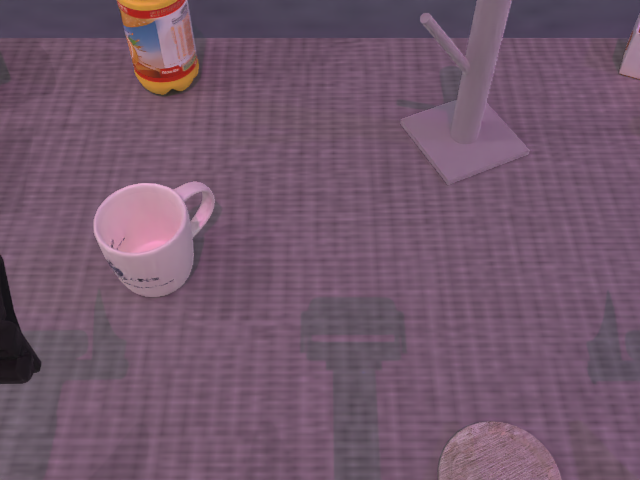} & \includegraphics[width=\linewidth]{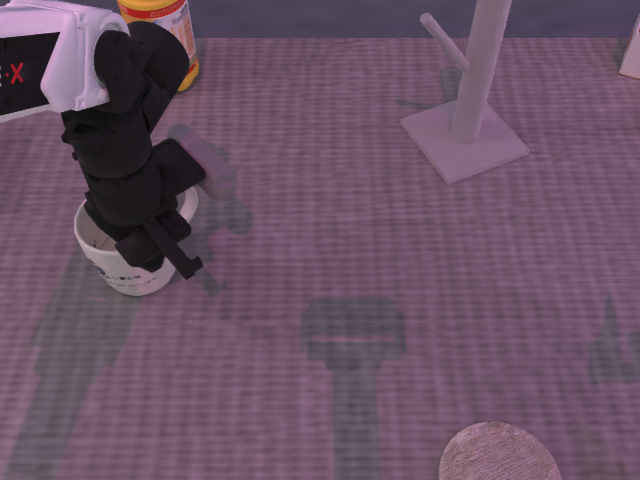} & \includegraphics[width=\linewidth]{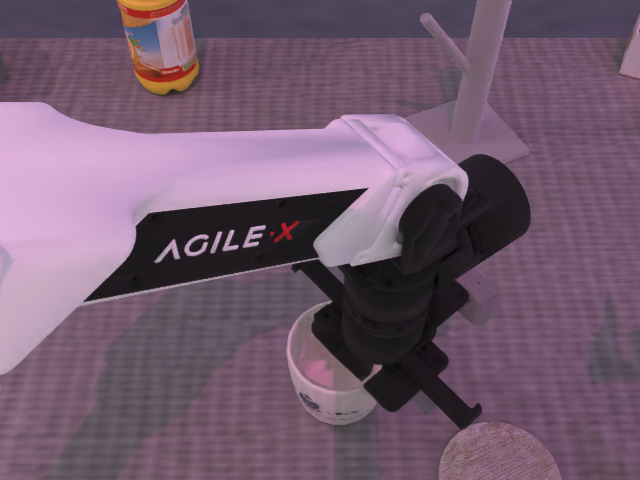} & \includegraphics[width=\linewidth]{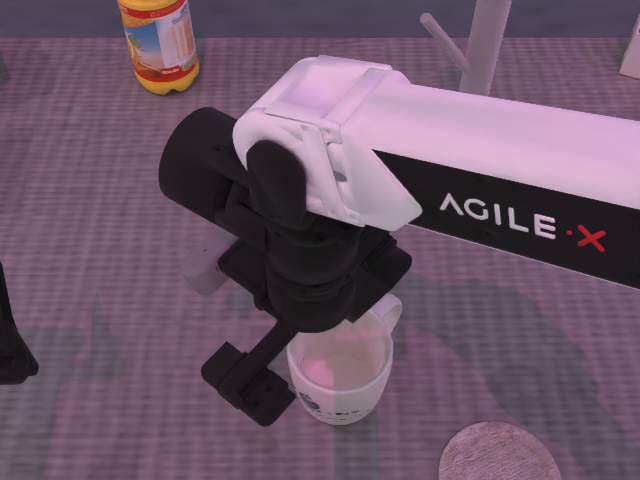} & \includegraphics[width=\linewidth]{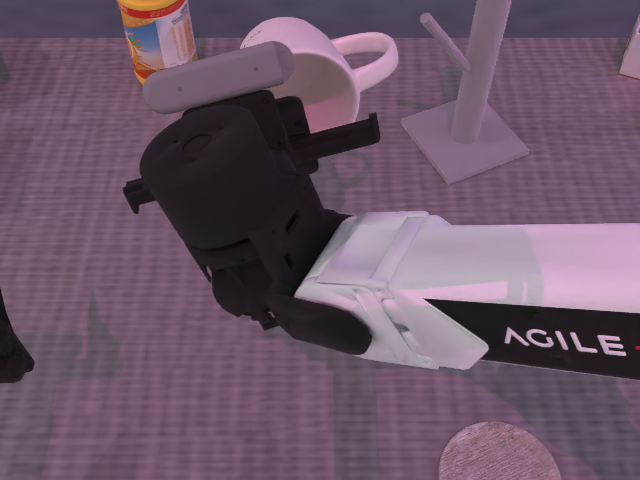} & \includegraphics[width=\linewidth]{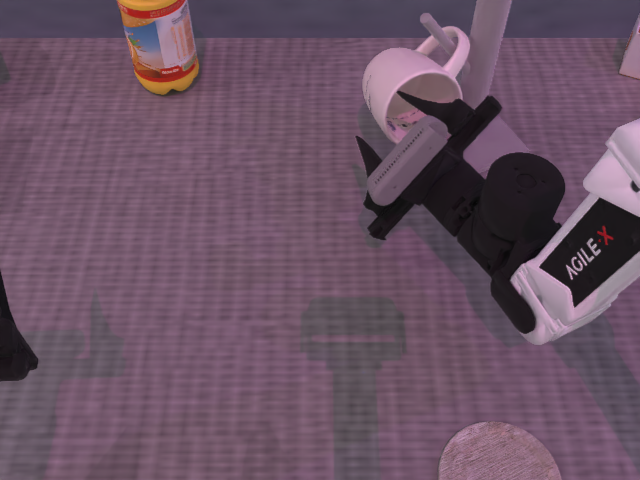} \\
    \rotatebox{90}{\scriptsize\parbox{1.55cm}{\centering hanging-mug, Actor-only}} & \includegraphics[width=\linewidth]{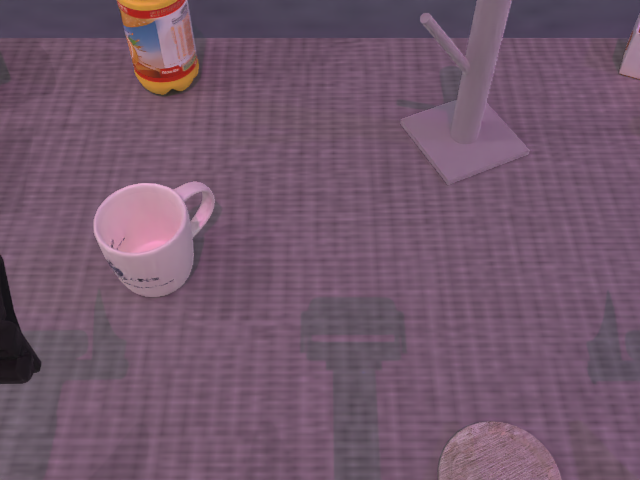} & \includegraphics[width=\linewidth]{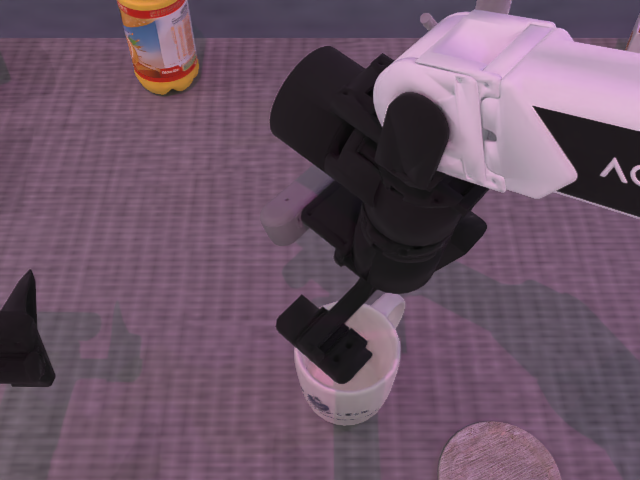} & \includegraphics[width=\linewidth]{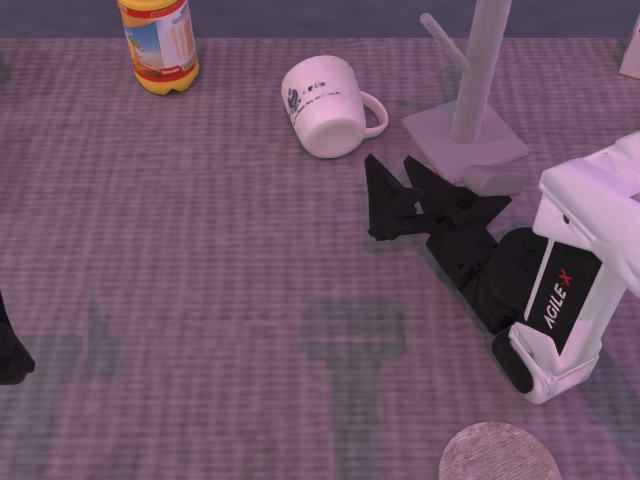} & \includegraphics[width=\linewidth]{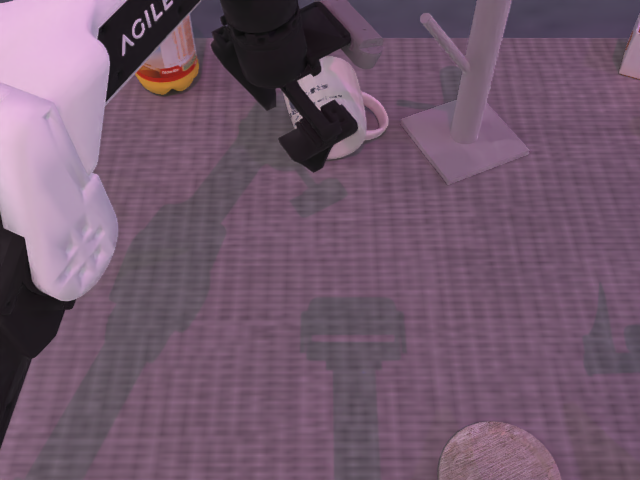} & \includegraphics[width=\linewidth]{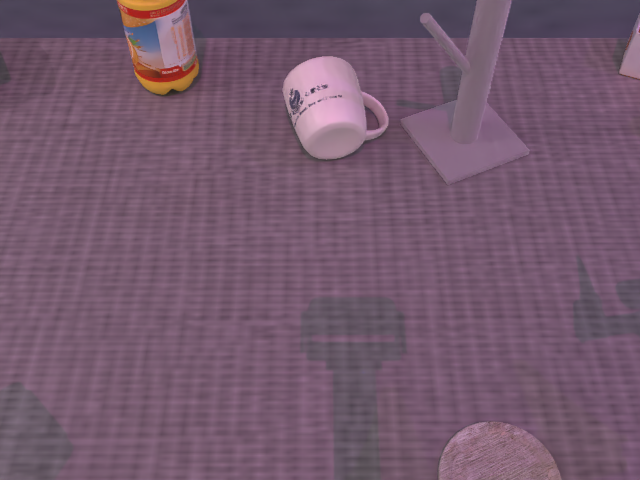} & \includegraphics[width=\linewidth]{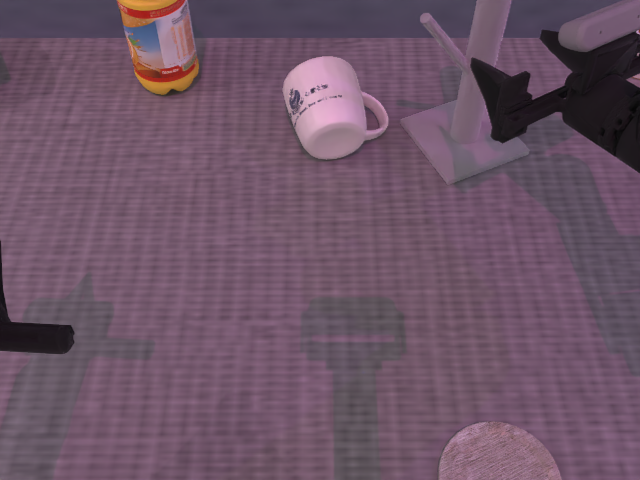} \\
    \rotatebox{90}{\scriptsize\parbox{1.55cm}{\centering can-to-basket, \method}} & \includegraphics[width=\linewidth]{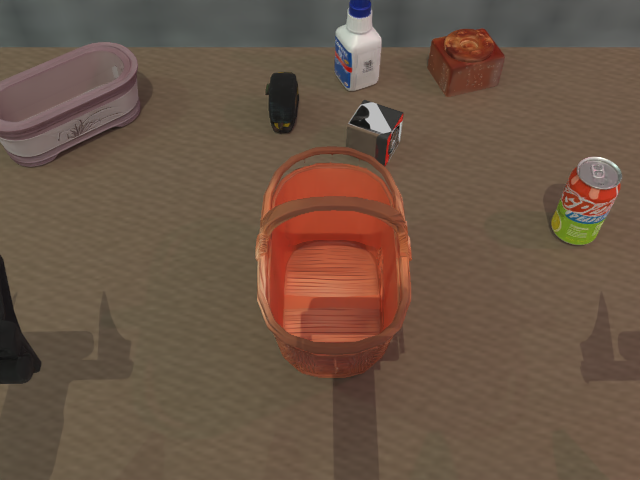} & \includegraphics[width=\linewidth]{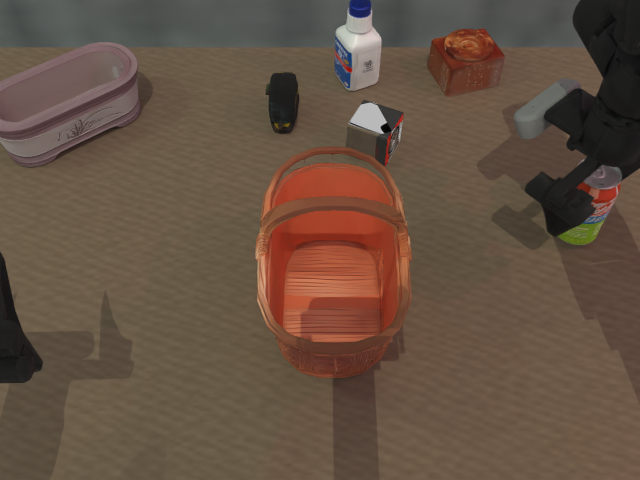} & \includegraphics[width=\linewidth]{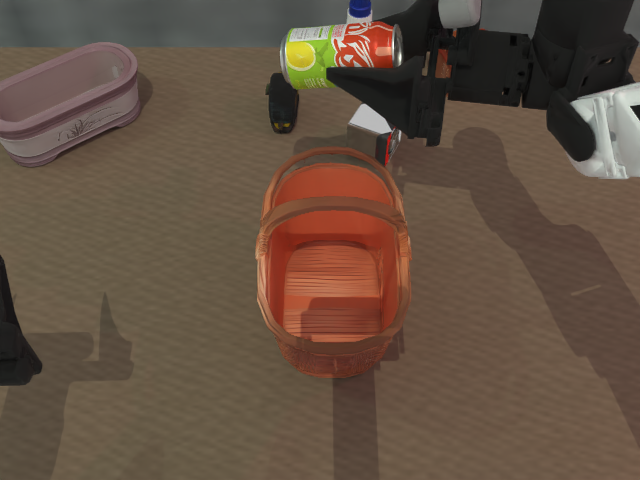} & \includegraphics[width=\linewidth]{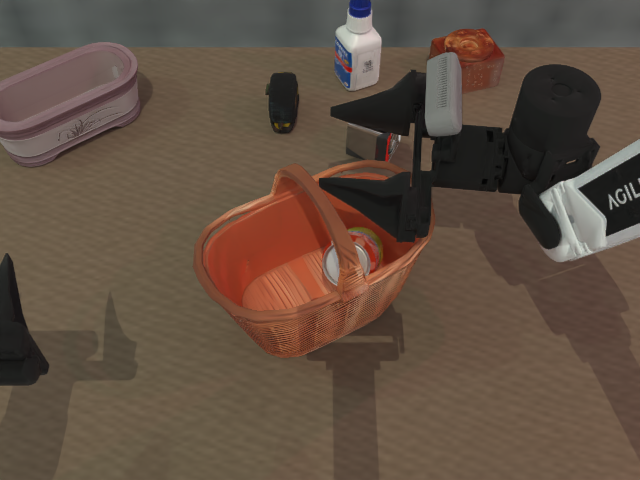} & \includegraphics[width=\linewidth]{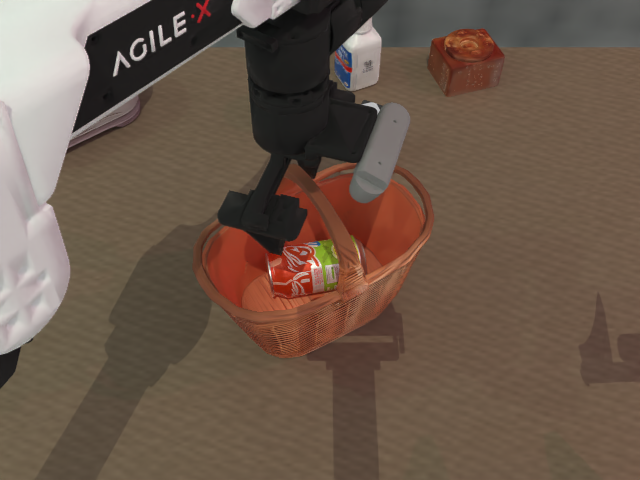} & \includegraphics[width=\linewidth]{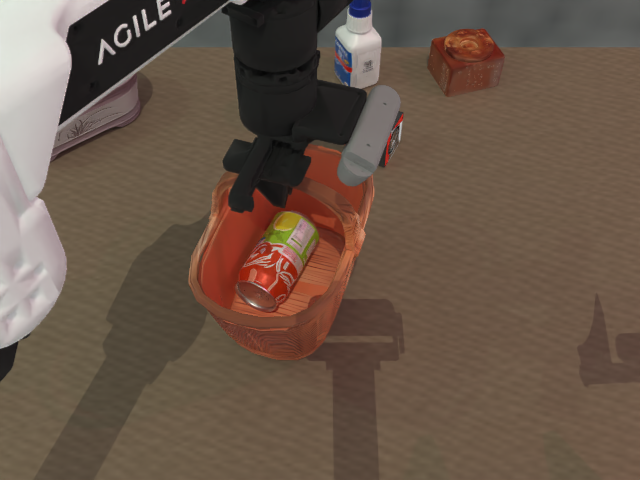} \\
    \rotatebox{90}{\scriptsize\parbox{1.55cm}{\centering can-to-basket, Actor-only}} & \includegraphics[width=\linewidth]{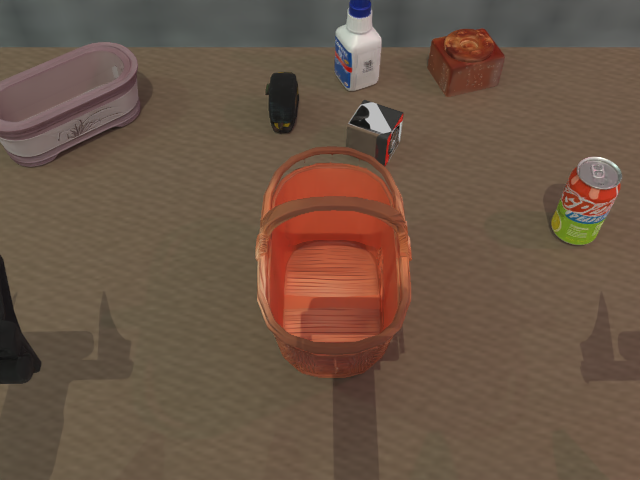} & \includegraphics[width=\linewidth]{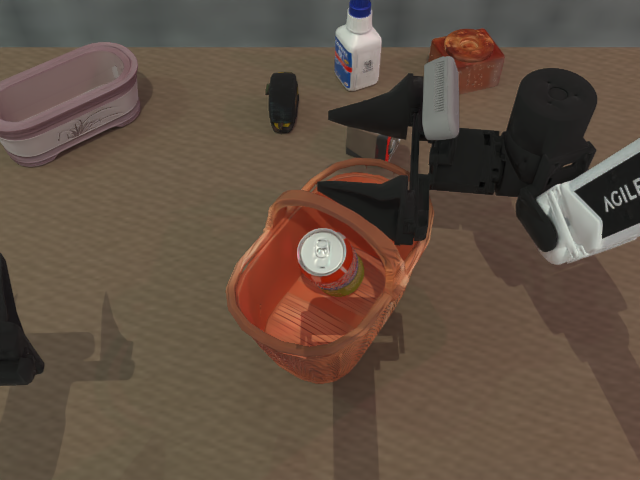} & \includegraphics[width=\linewidth]{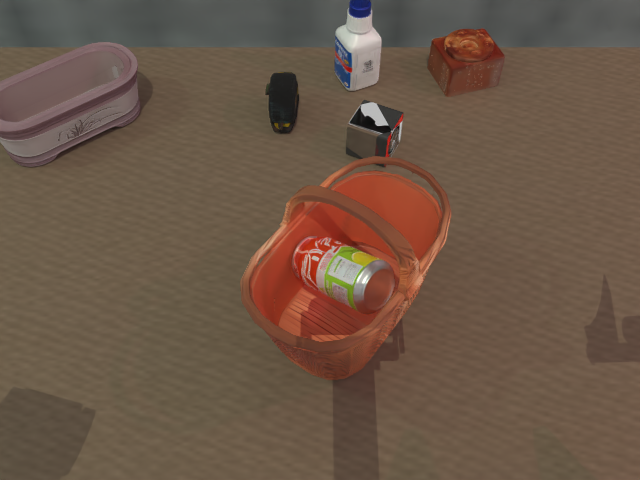} & \includegraphics[width=\linewidth]{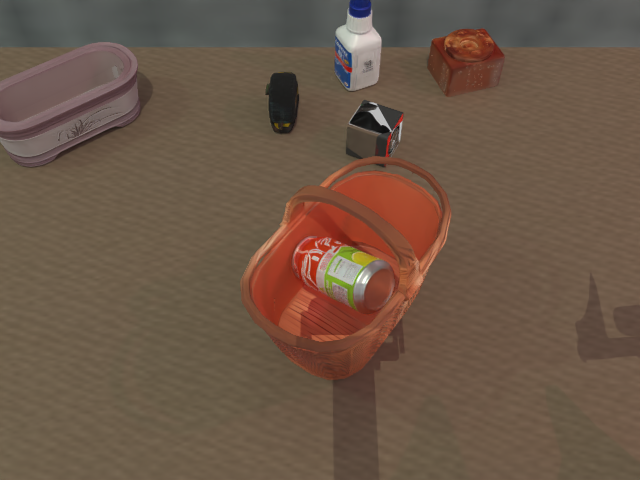} & \includegraphics[width=\linewidth]{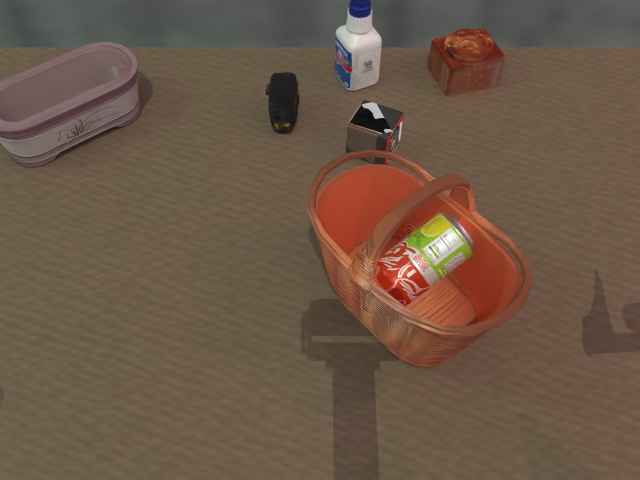} & \includegraphics[width=\linewidth]{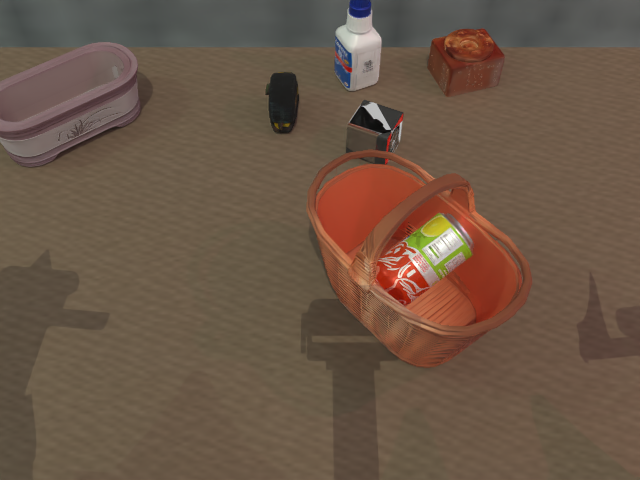} \\
  \end{tabular}
  \caption{Evaluation episodes from the same scene for \method and Actor-only training, head camera, six evenly spaced frames from the start to the end of the episode. \method succeeds on both tasks; Actor-only training fails.}
  \label{fig:supp-qual}
\end{figure*}

\Cref{fig:supp-qual} replays evaluation episodes in which \method succeeds and Actor-only training fails, from the same scene and in the evaluation setting. On hanging-mug, \method carries the mug to the rack and hangs it, while Actor-only training knocks the mug over and leaves it on the table. On can-to-basket, \method places the can and lifts the basket, while Actor-only training leaves the can resting against the rim and never lifts the basket.

\section{Interaction and compute budgets}
\label{sec:supp-budget}

\Cref{tab:supp-budget} counts the environment control steps used for training, and \cref{tab:supp-compute} the GPU time of the training updates. The updates of \method are light: 50 World steps and 10 Actor steps take about 8 GPU-minutes on hanging-mug, less than PPO, FPO and WAM-RL, whose Actor updates pass over every recorded decision. \method spends its additional interaction on executing candidate futures and on the refresh rollout, and the equal-interaction comparison below shows that its gain is not explained by this interaction alone.

\begin{table}[h]
  \centering\footnotesize
  \setlength{\tabcolsep}{3.5pt}
  \caption{Training interaction per method, in environment control steps. On hanging-mug we compare \method with Actor-only training, which uses the same Actor update.}
  \label{tab:supp-budget}
  \begin{tabular}{lcc}
    \toprule
    Method (control steps) & move-stapler & hanging-mug \\
    \midrule
    Actor-only & 7.8k & 26.4k \\
    PPO / FPO & 8.4k & \\
    WAM-RL & 16.7k & \\
    \method (credit + refresh) & 24.4k (15.6k + 8.8k) & 63.9k \\
    \bottomrule
  \end{tabular}
\end{table}

\begin{table}[h]
  \centering\footnotesize
  \setlength{\tabcolsep}{3.5pt}
  \caption{GPU time of the training updates on hanging-mug, in GPU-minutes on an RTX~4090.}
  \label{tab:supp-compute}
  \begin{tabular}{lc}
    \toprule
    Method & Updates (GPU-min) \\
    \midrule
    Actor-only (Actor) & 2.4 \\
    PPO (Actor) & 39 \\
    FPO (Actor) & 90 \\
    WAM-RL (World + Actor) & 45 \\
    \method (World + Actor) & 8.4 \\
    \bottomrule
  \end{tabular}
\end{table}

\paragraph{Equal interaction.} To separate how much interaction \method uses from where it spends it, we compare \method and Actor-only training at equal interaction in both directions (\cref{tab:supp-equal}). Giving Actor-only training additional TRAIN episodes up to the budget of \method does not close the gap on turn-switch: it reaches 60\%, below the standard Actor-only run (65\%), against 70\% for \method. Conversely, reducing \method to the budget of Actor-only training on hanging-mug, with fewer credit roots and 16 refresh episodes, still yields 34\% over 50 scenes against 28\% for Actor-only training. The gain of \method is therefore not explained by its additional interaction alone.

\begin{table}[h]
  \centering\footnotesize
  \setlength{\tabcolsep}{3pt}
  \caption{Comparison at equal training interaction. Success rate (\%); AO: Actor-only; steps: training control steps of \method / AO. The hanging-mug row comes from a second training run of that task.}
  \label{tab:supp-equal}
  \begin{tabular}{llccc}
    \toprule
    Task (scenes) & Equalized & Steps & \method & AO \\
    \midrule
    turn-switch (20) & AO raised & 16.5k/15.4k & \textbf{70} & 60 \\
    hanging-mug (50) & \method reduced & 24.5k/24.7k & \textbf{34} & 28 \\
    \bottomrule
  \end{tabular}
\end{table}

\section{Credit statistics and the effect of the World's choice}
\label{sec:supp-credit}

\Cref{tab:supp-credit} reports, for the training run of each task with the full estimator, the share of TRAIN scenes with mixed outcomes and the share of reliably ranked roots. Reliable credit appears where the current policy has mixed outcomes, most clearly on move-stapler.

\begin{table}[h]
  \centering\footnotesize
  \caption{Credit availability in the training runs (full estimator).}
  \label{tab:supp-credit}
  \begin{tabular}{lcc}
    \toprule
    Task (full estimator) & Mixed scenes & Reliable roots \\
    \midrule
    move-stapler & 7/8 & 5/8 \\
    hanging-mug & 3/8 & 1/8 \\
    turn-switch & 3/8 & 1/8 \\
    can-to-basket & 1/8 & 1/4 \\
    \bottomrule
  \end{tabular}
\end{table}

\paragraph{Variation of success across futures.} For every restored history with at least two candidate futures, we record the binary outcome $y_{ij}$ of future $i$ under Actor draw $j$, with draws shared across futures. We model $y_{ij}=m+u_i+e_{ij}$, where $u_i$ is the effect of the future and $e_{ij}$ the variation due to the Actor's draw, and estimate the variance of $u_i$ at each history by the method of moments of one-way random-effects analysis~\cite{searle1992variance}, $\hat\sigma_u^2=(\mathrm{MS}_{\rm between}-\mathrm{MS}_{\rm within})/n_0$, where $n_0$ is the effective number of draws per future. This estimator subtracts the spread that the Actor's draws alone would produce among equally good futures, and is unbiased, so it averages to zero when futures are interchangeable. We average $\hat\sigma_u^2$ over the 156 histories with mixed outcomes (of 511 histories from 19 tasks, LingBot-VA and FasterWAM) and report its square root, 0.21; the confidence interval resamples histories (2{,}000 bootstrap samples). Shuffling draws among the futures of each history gives an average of 0.00.

\paragraph{Spread of success and share of variance.} Write $p_i=m+u_i$ for the success probability of future $i$ at a history. For a binary outcome the law of total variance gives
\begin{equation}
  \mathrm{Var}(y)=\underbrace{\mathrm{Var}(p_i)}_{\sigma_u^2}+\underbrace{\E\big[p_i(1-p_i)\big]}_{\text{Actor draws}},
  \qquad
  \rho=\frac{\sigma_u^2}{\sigma_u^2+\E[p_i(1-p_i)]},
\end{equation}
where $\rho$ is the share of outcome variance due to the choice of future. At the open histories, $\hat\sigma_u^2=0.044$ and the within-future term is $0.209$, so $\hat\sigma_u=0.21$ and $\hat\rho=0.044/0.253\approx0.18$. Because a binary outcome keeps a Bernoulli variance $p(1-p)\le\tfrac14$ even when $p$ is known, $\rho$ stays moderate even when futures differ greatly. Two equally likely futures with $p=0.3$ and $p=0.7$ give $\sigma_u=0.2$, $\E[p(1-p)]=0.21$ and $\rho=0.04/0.25=0.16$. A spread of 21 percentage points therefore corresponds to choosing between a future that succeeds 30\% of the time and one that succeeds 70\% of the time.

\paragraph{The root of \cref{fig:teaser}.} The root is a hanging-mug history at control step 240. Candidates 1--4 succeed in 2/3, 1/3, 0/3 and 1/3 executions. The posterior means are 0.60, 0.40, 0.20 and 0.40, which give tilt weights $w=(1.43,0.96,0.64,0.96)$, and $\Pr(V_1>V_3)=0.93$. Imagined frames are decoded from the World's generated latents with the model's own video decoder; executed frames are simulator observations.

\section{Ranking futures by fidelity and by execution}
\label{sec:supp-fidelity}

For \cref{fig:choice} we use every candidate pair at the TRAIN roots of six runs: the two-candidate configuration on can-to-basket and hanging-mug, and the full estimator on move-stapler, hanging-mug, can-to-basket and turn-switch, 181 pairs at 41 roots. Fidelity scores a candidate by the negative mean squared difference between its generated video latent at the root decision and the latent of the observed continuation in the same window, averaged over its Actor draws. A fidelity preference counts only if it exceeds 0.075, the 95th percentile of the difference between two Actor draws of the same candidate (110 draw pairs). Success similarity scores a candidate against the mean latent of the other candidates' successful continuations at the same root, so that a candidate's own outcome is not used. Without the threshold, fidelity agrees with execution on 23 of the 57 pairs that execution separates (40\%).

\section{Further discussion}
\label{sec:supp-discussion}

\paragraph{Amortized choice.}
An alternative way to choose futures is to search at inference time: sample many candidates and rank them with a learned critic. \method instead amortizes the choice into the generator, using execution itself as the critic during training. This adds no inference cost and avoids training a value model over imagined videos, which would face the same confusion between appearance and consequence that motivates our approach. The two are complementary: a World improved by \method also provides better candidates to any test-time search.

\paragraph{Co-adaptation.}
World and Actor form a cooperative pair whose interface is the generated future, and improving either side moves that interface. Our results suggest that the two parts improve unevenly: an Actor aligned to a new World depends on that World, while a World improved by execution credit also helps an Actor that never saw it. This view treats refresh and alignment as the cost of keeping the Actor in step with the World rather than as an implementation detail, and it suggests longer schedules in which the two parts improve in alternation, each round's credit being collected under the Actor of the previous one.

\paragraph{Where credit lives.}
Execution credit concentrates where the current policy is at the margin between success and failure. Futures matter most at these histories, and they are also where post-training has the most to gain. This points to a natural curriculum for collecting interaction, and to a key question for real-world deployment: how to estimate the value of a future when histories cannot be restored, for example from reset-capable setups, digital twins, or critics trained on logged executions.

\end{document}